\pdfoutput=1
\documentclass[11pt,letterpaper]{article}

\usepackage[margin=1in,headheight=14pt,headsep=18pt]{geometry}
\usepackage[T1]{fontenc}
\usepackage[utf8]{inputenc}
\usepackage[sc]{mathpazo}        
\usepackage[final,tracking=smallcaps]{microtype}
\input{glyphtounicode}
\usepackage{xcolor}
\definecolor{inkblue}{HTML}{1C5CAB}
\definecolor{muted}{HTML}{52514E}
\definecolor{rowtint}{HTML}{EEF4FC}
\usepackage{graphicx}
\usepackage{booktabs}
\usepackage{array}
\usepackage{tabularx}
\usepackage{colortbl}
\usepackage{multirow}
\usepackage{float}
\usepackage[section]{placeins}  
\usepackage{siunitx}
\usepackage{enumitem}
\setlist{itemsep=2pt,topsep=4pt,leftmargin=1.6em}
\usepackage[font=small,labelfont=bf,textfont=normalfont,labelsep=period,skip=6pt,justification=justified,singlelinecheck=false]{caption}
\usepackage{titlesec}
\newcommand{\hangnum}[1]{\llap{\textcolor{inkblue}{#1}\hspace{0.75em}}}
\titleformat{\section}[hang]{\normalfont\large\bfseries\raggedright}{\hangnum{\thesection}}{0pt}{}
\titleformat{\subsection}[hang]{\normalfont\fontsize{12}{14}\selectfont\bfseries\raggedright}{\hangnum{\thesubsection}}{0pt}{}
\titleformat{\paragraph}[runin]{\normalfont\normalsize\bfseries}{}{0pt}{}[.]
\titlespacing*{\section}{0pt}{18pt plus 4pt minus 2pt}{7pt plus 2pt}
\titlespacing*{\subsection}{0pt}{12pt plus 3pt minus 2pt}{5pt plus 1pt}
\titlespacing*{\paragraph}{0pt}{6pt plus 2pt}{0.5em}

\usepackage{fancyhdr}
\fancypagestyle{plain}{\fancyhf{}\fancyfoot[C]{\footnotesize\color{muted}\thepage}}

\usepackage[authoryear,round,sort]{natbib}
\usepackage[colorlinks=true,linkcolor=inkblue,citecolor=inkblue,urlcolor=inkblue,hyperfootnotes=false,pdfauthor={Surya Saka},pdftitle={Reading the Bench: Forecasting Appellate Outcomes from Judges' Words and Voices with Large Language Models},pdfsubject={},pdfkeywords={},pdfcreator={},pdfproducer={}]{hyperref}
\makeatletter
\newcommand*{\doi}{\begingroup\catcode`\_=12 \catcode`\#=12 \catcode`\%=12 \catcode`\~=12 \catcode`\&=12 \doi@}
\newcommand*{\doi@}[1]{\endgroup doi: \href{https://doi.org/#1}{\nolinkurl{#1}}}
\makeatother
\usepackage[nameinlink,capitalise,noabbrev]{cleveref}
\crefname{figure}{Figure}{Figures}
\crefname{table}{Table}{Tables}
\crefname{section}{Section}{Sections}
\crefname{appendix}{Appendix}{Appendices}

\newcolumntype{L}[1]{>{\raggedright\arraybackslash}p{#1}}


\renewenvironment{abstract}{%
  \par\noindent{\small\color{inkblue}\textsc{\textls[80]{abstract}}}\par\vspace{5pt}%
  \noindent\ignorespaces}{\par}

\begin{document}

\hypersetup{pageanchor=false}
\begin{titlepage}
\thispagestyle{empty}
\setlength{\parindent}{0pt}
\vspace*{0.1in}
{\raggedright\fontsize{25}{30}\selectfont\bfseries Reading the Bench:\par}
\vspace{10pt}
{\raggedright\Large Forecasting Appellate Outcomes from Judges' Words\\ and Voices with Large Language Models\par}
\vspace{20pt}
{\large Surya Saka$^{\ast 1}$\par}
\vspace{3pt}
{\small\color{muted}$^{1}$JudicialMind\par}
\begingroup
\renewcommand{\thefootnote}{\fnsymbol{footnote}}%
\footnotetext[1]{\href{mailto:Surya@judicialmind.ai}{Surya@judicialmind.ai}}%
\endgroup
\vspace{16pt}
{\color{muted!45}\rule{\textwidth}{0.4pt}\par}
\vspace{12pt}
\begin{abstract}
\noindent Oral argument is the only public window we have onto how appellate judges react to cases before deciding them. Prior evidence comes almost entirely from the U.S. Supreme Court -- from justices' questions and vocal pitch -- leaving open whether those patterns transfer beyond one court, hand-built measures, and in-sample fits. This study examines 8,581 argued appeals across seven federal courts of appeals (23,347 judge votes, 2007--2026) and 303 Supreme Court cases, combining argument transcripts (with each judge's remarks identified), vocal pitch and loudness relative to each judge's own voice, and LLM-assigned stance labels toward the arguing attorney (audited by a second LLM from another provider: 89\% agreement, $\kappa=0.80$). Three findings stand out. First, asymmetric judicial hostility strongly predicts votes: one standard deviation more hostility to an attorney lowers the odds of a vote for that side by 39\%, with the same direction for all 25 focal judges, while vocal pitch adds a smaller, independent signal that replicates the Supreme Court finding in the circuits. Second, on 279 appeals decided after an LLM's training cutoff, with outcomes hidden, the model reading the transcript calls 80\% of outcomes correctly (AUC 0.87) against 65\% for always predicting affirmance; voice measurements, judges' most similar prior cases, and our feature model add no further gain. Third, linking 8,372 written opinions back to argument remarks shows that judges raised 86\% of the facts the court called decisive, and 75\% of remarks about relied-on facts were hostile to the side a fact hurt versus 54\% to the side it helped. We conclude by discussing what these signals support, where they fail, and how privacy laws constrain judge-level analytics.
\end{abstract}

\vspace{14pt}
{\small\textbf{Keywords.} oral argument; judicial behavior; federal courts of appeals; vocal pitch; large language models; outcome prediction; data contamination; legal reasoning\par}
\vspace{6pt}
{\small\textbf{Identity masking.} Judges are labeled Judge 01 to Judge 25 and Justices A to E, circuits Circuit 1 to Circuit 7, all in random order. No case names, party names, lawyer names, docket numbers, or verbatim quotations appear anywhere in this paper.\par}
\end{titlepage}
\hypersetup{pageanchor=true}

\begin{figure}[htbp]
\centering
\includegraphics[width=\textwidth]{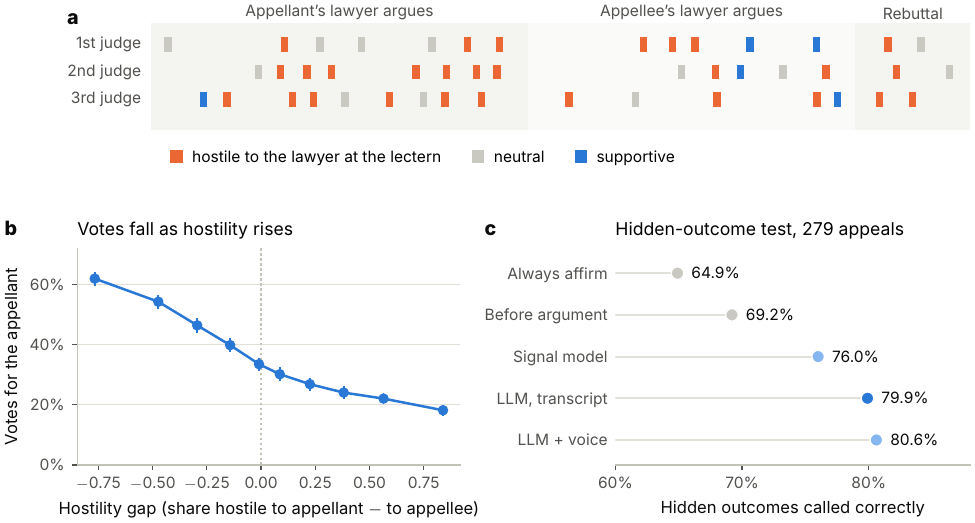}
\caption{\textbf{What the bench reveals.} (a) Schematic: each mark is one judge remark during argument. The colors indicate whether the remark is hostile to the lawyer currently at the lectern. The hostility gap, our main measure, is the fraction of a judge's remarks that are hostile to the appellant's lawyer, minus the fraction hostile to the appellee's lawyer. (b) In 16,996 votes cast by judges who addressed both lawyers, the fraction of votes in favor of the appellant decreases monotonically with the judge's hostility gap (deciles; bars are 95\% intervals). (c) On 279 appeals with decisions after the LLM training data, and the outcome masked, LLM-B reading the transcripts predicts the outcome with 80\% accuracy. Both the ``before argument'' model (with the court, case area, panel, and lawyers as inputs) and the ``signal model'' (with our audio and transcript measures as inputs) were trained on previous appeals. Information available before argument provides a slight improvement on predicting that every decision will affirm the lower court. Appending voice measurements to the transcript has no additional benefit.}
\label{fig:teaser}
\end{figure}

\section{Introduction}
\label{sec:intro}

The judges deliberate privately, but argue publicly. Prior to a case's submission to decision, the judges on the panel will have twenty to forty minutes to question the attorneys in the case, interrupt them, concede some points and press others. For lawyers this is their last shot to convince a judge to change course. For scholars and other interested observers, oral argument is the only opportunity to detect which way judges are leaning before their written decision appears weeks or months later. It has long been thought that the court `tips its hand' through the nature of the questions asked by the panel (\cref{fig:teaser}a). The question we seek to address is how much, and in what channels, judges tip their hand during oral argument and whether the public signals they give are powerful enough to be used to predict the outcomes of cases that are not yet public.

The overwhelming bulk of evidence on this question comes from the U.S. Supreme Court, where justices ask more questions \citep{shullman2004illusion,johnson2009inquiring,epstein2010inferring}, and use more unpleasant language \citep{black2011emotions} and higher vocal pitch \citep{dietrich2019emotional}, when questioning the party they go on to vote against. These findings are developed, though, using in-sample model fits and manually-coded or word-list metrics for tone on one court with only nine justices. The federal courts of appeals conduct hundreds of times as many argued cases, with shifting three-judge panels, half the amount of argument, and the majority of decisions coming without published opinions. The extent to which the regularities of oral argument behavior in the Supreme Court generalize to the lower courts, and to the extent to which they are predictable rather than merely descriptive, is unknown.

Answering these questions at scale raises four problems. \emph{First}, measurement: an argument recording is an undifferentiated stream of speech, and every quantity of interest (who spoke, to which side, in what tone, at what pitch relative to that speaker's own voice) has to be recovered automatically and then shown to be valid. \emph{Second}, attribution across channels: what a judge says and how a judge sounds are correlated, so the contribution of audio has to be separated from that of the transcript rather than assumed. \emph{Third}, evaluation: the strongest available predictors are large language models (LLMs), and an LLM may simply remember how a published case came out \citep{sainz2023nlp,golchin2024time}; a claim that such a model ``predicts'' outcomes is only credible on cases decided after its training data. \emph{Fourth}, reasons: even a perfect predictor would not tell us whether what judges press on at argument is what later decides the case.

We solve these problems with a pipeline (detailed in \cref{fig:pipeline}) that converts the recorded speech and written opinions to a table of judge-by-case-by-side. Our speech-recognition system transcribes and separates speakers in each argument. We then associate each speaker to a member of the judicial panel or counsel representing one of the two sides in the case. We label each judge comment with the side who was at the lectern at the time of the remark. We compute metrics about the pitch, loudness, and speech rate of the comment in terms of the judge's own voice. We use an LLM to infer whether the comment was critical, neutral, or sympathetic to the lawyer presenting the argument. A second LLM from another provider then re-labels a 30\% sample, and we replicate the Supreme Court pitch result as a sanity check on our acoustic metrics. We also test the accuracy of speaker attribution against vocal ranges of the judges. For the decision side, an LLM reads each written opinion, listing the facts considered relevant by the court to its decision and which side each fact helped, and then tries to associate them with the judges' comments at argument.

Four results. (i) Hostility asymmetry is the main driver. A standard deviation more hostility to one side cuts the odds that a judge voted for that side by 39\%; the association is uniformly signed for all 25 focal judges and, again, for the Supreme Court justices. Pitch sends a small independent signal too - which we reproduce from the Supreme Court in the circuits - but it is weak even after controlling for content. (ii) Content is where the information is. Pitch is a separate signal (low correlation with the content) but it barely improves prediction. (iii) Judges can be predicted before their decision comes out. Outcomes predicted at case level from information available prior to argument achieve an AUC of 0.63; including the argument transcript improves this to 0.76 with case-grouped cross-validation. This improvement generalises forward in time too: in a hidden-outcome test in which we withhold cases decided after an LLM's training data (279 appeals), our model's reading of the transcript correctly predicts 80\% of outcomes (AUC 0.87). Measuring the judges' voice and retrieving these same judges' previous cases fail to outperform the LLM approach (\cref{fig:teaser}c). (iv) Judges talk about the facts that will matter. Judges raised 86\% of the facts ultimately designated by the court as decisive in the appeals we study. Judges' statements about facts ultimately relied on by the court tended to contain hostility against the side which facts disadvantaged more than toward the side which facts advantaged.

Our work makes four contributions.
\begin{enumerate}
\item \textbf{A large multimodal study of appellate argument}, the largest dataset of its kind to date, covering 23,347 judge votes cast by 492 judges across seven federal circuits with validated automated measures of content, delivery, and stance, alongside a Supreme Court comparison.
\item \textbf{A decomposition of what the bench reveals}, separating the transcript from the audio and pre-argument information from argument signals, with hierarchical model estimates for each of the 25 focal judges.
\item \textbf{A contamination-controlled benchmark for outcome prediction}: hidden outcomes, cases decided after the model's training data, and a caption-only probe that measures how much the model remembers from older cases.
\item \textbf{A fact-level link between argument and opinion}, testing whether judges' reactions during oral argument anticipate the reasons courts give in their written decisions.
\end{enumerate}

Two caveats frame everything that follows. The results are associations: a judge's reactions mostly reveal a leaning, and nothing here shows that reactions cause votes. And because judge-level analytics are sensitive, and in some jurisdictions restricted, we mask every judge, justice, circuit, and case, and we report judge-level results only under random labels (\cref{sec:ethics}).

The rest of the paper is structured as follows: Section \Cref{sec:related} presents related work; Section \cref{sec:data,sec:measure,sec:validation} describes the data, measurement, and validation of measurement; Section \cref{sec:reactions,sec:audio,sec:prediction,sec:hidden,sec:facts,sec:panels} presents our results; Section \cref{sec:robust} discusses robustness checks of our results; and Section \cref{sec:discussion} outlines the implications, ethical considerations, and limitations of our work.

\section{Related work}
\label{sec:related}

\paragraph{Oral argument and judicial votes} At the Supreme Court, we already know that argument bears a significant amount of information about the direction in which justices vote. Supreme Court justices ask questions (and speak overall) more toward the side with whom they disagree \citep{shullman2004illusion,johnson2009inquiring,epstein2010inferring} . Contemporaneous observers' ratings of the quality of lawyer argument predict votes even controlling for ideology \citep{johnson2006influence} . The use of emotionally toned words is negatively associated with voting for that side \citep{black2011emotions} and justices occasionally reverse initial positions after hearing argument \citep{ringsmuth2013voting} . Interruptions are distributed by gender, ideology, and seniority \citep{jacobi2017interrupted,patton2017lawyer} . All these studies work from the transcript as the authoritative record of argument, the majority counting the number of words spoken, questions asked, or terms from a dictionary; only a minority making any use of the audio track at all.

\paragraph{Voice as evidence} Speech Much work has found correlations between the pitch of an individual's speech and emotional arousal (e.g \citet{dietrich2019pitch}. for members of Congress). There are also more fine-grained results, like the fact that justices speak to those they will vote against at a higher relative pitch compared to speaking to those they will vote with (\citet{dietrich2019emotional}), providing a complement to text-based predictors. Moreover, \citet{chen2016masculinity} find that perceptions of advocates' voices are correlated with case outcomes. All of this work is in the Supreme Court. Does pitch also have predictive power in the courts of appeals? How much of the information is already captured by the words themselves? Can we make use of pitch information in our modern text-based model? We ask these questions in \cref{sec:reactions,sec:audio,sec:hidden}.

\paragraph{The courts of appeals} The major contribution of research on federal circuits has been the role of the panel composition on the decision of cases. The party of the appointing president accounts for judges' votes in areas that are ideologically salient \citep{sunstein2004ideological,sunstein2006political,kastellec2013racial,boyd2010untangling}, and the composition of the rest of the panel shifts a judge's vote. Moreover, dissent is very rare and costs a lot for judges in the federal circuits \citep{epstein2011dissent} and the general behavior of federal judges has been modeled extensively \citep{epstein2013behavior}. We replicate the results about panel composition \cref{sec:panels} and evaluate the value added by argument above and beyond.

\paragraph{Predicting legal outcomes} Several recent works use machine learning models to predict Supreme Court votes from case characteristics and the voting histories of justices \citep{katz2017general} or from descriptions of facts in judgments of the European Court of Human Rights \citep{aletras2016predicting,medvedeva2020using,chalkidis2019neural}. These systems are evaluated on post-decision text, and thus trivially receive information about the decision. Large language models have recently achieved strong performance on various legal reasoning tasks \citep{guha2023legalbench} and have been used for judgment prediction \citep{shui2023comprehensive}. Our setting is different in two respects which are central for evaluating systems' performance: the information provided about the case is not the judgment but the parties' arguments in advance of the decision, and the cases we test on were decided after the model was trained.

\paragraph{Language models as annotators and their contamination} LLMs have been shown to replace crowd annotators for a range of text-classification tasks \citep{gilardi2023chatgpt,ziems2024can} but the labels they produce must be audited -- we use a second model from a different provider. If LLMs are the prediction models in an evaluation, benchmark items could have occurred in their pre-training data \citep{sainz2023nlp,golchin2024time}. We therefore audit for data leakage temporally using the model's training cutoff date, and directly by using the caption-only setting to probe memorization. Our retrieval experiment follows the ``retrieval-augmented'' setup, consisting of a dense retriever and a cross-encoder reranker \citep{lewis2020retrieval,karpukhin2020dense,nogueira2019passage}.

\section{Data}
\label{sec:data}

\subsection{Courts of appeals}

\begin{figure}[htbp]
\centering
\includegraphics[width=\textwidth]{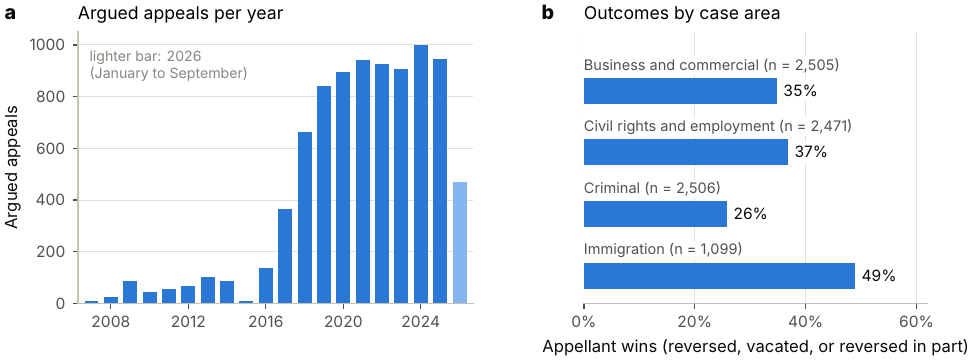}
\caption{\textbf{The circuit sample.} (a) Distribution of all argued appeals with public recordings and a matched decision, by year of argument (2026 is a partial year). (b) Distribution of all appealed cases (with public recordings) in which the appellant secured a full reversal, partial reversal, or vacatur of the trial court decision, by area of law.}
\label{fig:data}
\end{figure}

We construct our sample of circuit court arguments around 25 focal judges across seven federal courts of appeals. These courts upload oral argument recordings to their websites. A non-profit archive of legal data reposts these and files of written opinions, and we merged these two data sources by docket number: for each oral argument recording in these courts, we kept the earliest decision filed between three days before and three years after oral argument (53,823 argument recordings had a corresponding decision). We sample those recordings where a focal judge is present with stratification such that focal judges contribute an approximately equal number of appeals (100--150) from four different areas of law where available. Of these 9,306 recordings, we transcribe them all and 8,581 have decided outcomes which is our sample (\cref{tab:data}). Each panel has three judges, so our sample includes the votes of another 467 judges who served on panels with the focal judges. Appeals were argued between 2007 and September 2026, mostly since 2017 (\cref{fig:data}a).

\begin{table}[htbp]
\centering
\caption{\textbf{Sample.} The circuit numbers refer to argued appeals with a match. Votes are on a judge level and dissent adjusted. The supreme court numbers cover argued cases in which one of the five focal justices sat.}
\label{tab:data}
\small
\begin{tabular}{@{}lr@{\hspace{2.2em}}lr@{}}
\toprule
\multicolumn{2}{@{}l}{\bfseries Federal courts of appeals} & \multicolumn{2}{l@{}}{\bfseries Supreme Court} \\
\midrule
Recordings transcribed & 9,306 & Argued cases & 303 \\
Appeals with matched decision & 8,581 & Terms & 1991--2025 \\
Judge votes & 23,347 & Justice votes & 2,371 \\
Distinct judges & 492 & Focal justices & 5 \\
Focal judges & 25 & Justice remarks with stance labels & 38,711 \\
Votes cast by focal judges & 9,898 & Petitioner won & 69.0\% \\
Judge remarks with stance labels & 404,541 & & \\
Appellant won & 34.5\% & & \\
Dissenting votes & 487 & & \\
\bottomrule
\end{tabular}
\end{table}

\paragraph{Outcomes and votes} We code decisions as affirmed (5,417 cases or 63.1\%), reversed or vacated (1,855 cases or 21.6\%), reversed or vacated in part (1,109 cases or 12.9\%), or dismissed (200 cases or 2.3\%). The appellant wins when the disposition is to reverse or vacate (in whole or in part). The win rate for appellants is 34.5\%. Dispositions were coded from the opinion text using LLM-C, which matches the rule-based coding of the decretal language (final page of the opinion) 90\% of the time. The individual judge vote is equal to the panel vote unless the judge dissents, in which case the vote is reversed. Dissents are identified in the opinion text and comprise 487 of 23,347 judge votes, or 2.1\%.

\paragraph{Case areas} For each audio recording, the LLM classifier LLM-C assigned the case area based on the case caption, the court or administrative agency appealed from, the nature of suit code in the docket sheet, and the beginning of the oral argument where advocates typically state who they represent. We selected four case areas for this analysis: business and commercial cases ( 2,505 cases), civil rights and employment cases ( 2,471 cases), criminal appeals ( 2,506 cases), and immigration petitions ( 1,099 cases). A second classifier by a different commercial provider agreed with the case area classification in $\kappa=0.84$ \citep{cohen1960coefficient} . The appeal win rate for the appellant varies by case area, from 25.8\% in criminal appeals to 48.9\% in immigration petitions \cref{fig:data}b .

\paragraph{Focal judges} We chose the 25 focal judges because each had numerous recorded arguments over multiple case areas (each judge contributes between 286 and 513 votes to the analysis sample). The judges were selected to represent an even breakdown by the party affiliation of the appointing President (13 were appointed by Democratic Presidents; 12 by Republican Presidents). 7 of the judges are women. We designate these judges as Judge 01-Judge 25, assigned by random order, so that designation does not convey information about which court the judge sits on, whether he or she is a senior judge, party affiliation or sex. All the other 467 judges are included in all of our pooled analyses, but are never reported on individually.

\paragraph{Panel and party} We obtain information on the party of the appointing president for every judge by searching through publicly available biographical information on federal judges. We can obtain party information for 77\% of the votes cast by judges. Every appeal heard on a panel contains at least one member of that panel for whom party is known. We consider the fraction of judges on the three-member panel appointed by Democratic presidents.

\paragraph{Lawyers} In the first sentences of each lawyer's opening argument, we identified the party they were representing for our party classification. Lawyers usually identify themselves and their client in the first one or two sentences of their opening argument. Party was classified as Federal Government; State and Local Government; Public Defender or Appointed Counsel; Private Counsel; or Self-Represented Litigant (LLM-C). Of the 16,802 Lawyer opening sentences, there were 9,343 representing private counsel, 3,661 federal government lawyers, 2,208 public defender/appointed counsel, 1,172 state and local government lawyers, and 175 self-represented litigants. 243 opening sentences were not classified.

\subsection{Supreme Court}

We use this sample both to replicate an existing study in order to validate our measures and to compare the circuits to the one court for which argument has been extensively studied. Public recordings with transcripts with time-stamps of speakers and a database of public votes by justices are available for this court. The replication follows \citet{dietrich2019emotional} using the 1982 to 2014 terms (3127 votes of justices for which pitches toward both sides were measured), the study comparison uses the 303 cases in the 1991 to 2025 terms that were argued and included in our analysis for at least one of the five justices currently serving, with all votes of all justices (2371 votes), and the stance of all remarks (38711 remarks of justices in these cases) labeled following the same procedure as for the circuits. The five justices are in a random order referred to as Justice A to Justice E.

\section{Measurement}
\label{sec:measure}

\begin{figure}[htbp]
\centering
\includegraphics[width=\textwidth]{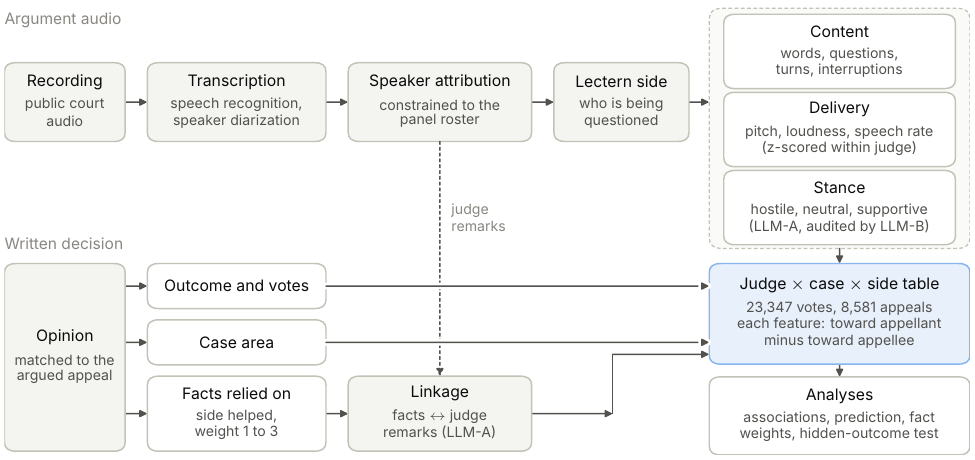}
\caption{\textbf{From recordings and opinions to a judge-by-case-by-side table.} The audio path returns who spoke and on which side, what was spoken, how it was spoken, and in what posture. The decision path returns the case outcome, the votes of each judge, the domain of the case, and factual assumptions cited by the court (these are linked to the judges' remarks). The dashed frame includes remark level metrics. LLM-A, LLM-B and LLM-C refer to three large language models from three different providers.}
\label{fig:pipeline}
\end{figure}

\Cref{fig:pipeline} depicts the overall pipeline of measurements we conducted. Each module answers a particular question about arguments. For each measurement module we identify the independent data or models to be compared against \cref{sec:validation}. We discuss each module in the order in which they are run.

\subsection{Transcription and speaker attribution}

A recording becomes useful only once each stretch of speech is tied to a person. We transcribed all recordings with a commercial speech-recognition service that returns word timings and anonymous speaker clusters \citep{park2022review}, and asked the same service to name the clusters using the panel's roster and two counsel roles (appellant's and appellee's lawyer). Restricting identification to the three judges known to have sat, rather than to every judge of the court, turns an open-set problem into a choice among five labels. When the service failed or named fewer than two judges (434 recordings, 4.7\%), LLM-A assigned the clusters from the transcript alone, using conversational cues: the presiding judge calls the case and manages time, lawyers open by identifying their client, and lawyers often address a judge by name immediately after that judge speaks. Judge names were then normalized to a court-specific key, with first initials added where two judges of the same court share a surname. Judge utterances whose speaker could not be tied to a named judge (3.2\%) were dropped.

\subsection{Which side is at the lectern}

Judge remarks are context-dependent, and only meaningful relative to the lawyer that is in the lectern at the time of the remark. We define the side in the lectern as the last lawyer turn of at least 25 words; shorter turns by lawyers (e.g., ``Yes, Your Honor.'') do not count. Then each judge remark is assigned to the side that was in the lectern at the time of the remark. Finally, each argument is split into three segments, the appellant's opening argument, the appellee argument, and the appellant's rebuttal. This rule works well on the typical pattern, in which a judge poses a question to one side and then waits for a brief answer before that side continues their argument. This approach removes the need for manually labeling the boundaries of judge questions.

\subsection{Content}

For each judge and side we collect the number of words spoken by judges to that side, the number of question marks in the judges' transcript, the number of speaking turns taken by judges to that side, and interruptions -- judge turns that occur less than 0.35 seconds after the lawyer's turn and after which the lawyer had not completed the last sentence. We also calculate the bench share -- i.e. the percentage of words spoken while that side was at the lectern that are spoken by judges.

\subsection{Delivery}

Acoustic features may contribute useful information about speaker arousal \citep{dietrich2019pitch}, though they are only comparable across utterances from the same speaker. For each remark, we estimated pitch using the autocorrelation-based algorithm of \citet{boersma1993accurate} (implemented in Praat's Parselmouth package \citealp{jadoul2018parselmouth}), using a 60--500 Hz search range and the median across voiced frames as a per-remark measure. We also measured average loudness and speech rate (words per second). For remarks with fewer than 30 voiced frames (0.3 seconds), pitch is undefined. These acoustic measures are then standardized within each judge, so that a value of $+1$ indicates a judge-specific measure one standard deviation above his/her mean. We do this within speaker, rather than within argumentation segment, to preserve arousal that is sustained over an entire argument. Any between-argument baseline variation in arousal is thus removed by our treatment of between-judge differences in the next section.

\subsection{Stance}

While the number of questions and words show the difference in judicial styles, they do not capture whether a judge is trying to challenge or help the attorney. We asked LLM-A to label all judicial remarks of three or more words as either hostile (hostile or skeptical questions challenging, attacking, or pressing on a weakness of the position argued by the attorney (including sarcastic or incredulous remarks)), neutral (clarifying questions, establishing facts, procedural matters, simple follow-up questions, statements of thanks or time management), or supportive (remarks which help the attorney, suggest a way to frame a point favorably, state or imply agreement, or are sympathetic to the attorney). The model was prompted with the first 80 words of the judicial remark and the first 30 words of the previous turn (see \cref{app:codebook} for the codebook). It was instructed to label the stance toward the attorney's position, and not the judge's overall mood. All remarks from the same argument were labeled in batches of 50. This procedure ensures that the model will not develop an attitude toward either the government or the accused side since we never revealed which side an attorney was defending. Overall we labeled 404,541 remarks by circuit judges and 38,711 by the Supreme Court justices. We also ran a second LLM (LLM-B) to label all remarks in a random 30\% of recordings (117,054 remarks). We use this random subset to estimate the reliability of the labels and to rerun the major models to use LLM-B labels instead.

We measure circuit remarks similarly, and, as anticipated, comment is skewed adversarially: 53.0\% hostile, 5.2\% supportive. This reflects the fact that appellate questions principally challenge weakness, and is also why our measures are differences rather than levels.

\subsection{Judge-by-case-by-side features}

For each judge $j$ in case $c$ for each side $s \in \{\mathrm{A},\mathrm{E}\}$, either appellant or appellee, we aggregate our measures at the remark level into shares or averages: the share of judge $j$'s remarks directed at $s$ which are hostile $H_{jc}^{s}$ or supportive $S_{jc}^{s}$, the mean value of standardized pitch and loudness measures, and total number of words, questions, conversational turns and interruptions. In our analyses, we consider only the difference between the sides in the panel for all these measures ( $\Delta x_{jc} = x_{jc}^{\mathrm{A}} - x_{jc}^{\mathrm{E}}$ ), which means that a judge with a positive value for hostility is one who is more hostile toward the appellant than the appellee. We do so to eliminate constant effects due to a judge who is hostile towards both sides of any case, or a difficult case leading to hostile questioning directed at both sides. The stance and pitch gaps are only available in those cases where the judge spoke to both sides of the case, present in 16,927 (72.5\%) of the 23,347 votes.

\subsection{Facts relied on and their link to the argument}

Do Judges Reflect the Reasoning of the Final Decision in Their Comments During Argument? To answer this question, we code facts and issues discussed in opinions that justify appeals court decisions. For every appeal with an opinion exceeding 1,500 characters, we use LLM-A to read an excerpt of the decision (the court's reasoning at the beginning and the conclusion, up to 2,000 words) and identify up to five facts or legal issues the decision references as the basis for the ruling. For each fact or issue, LLM-A codes (i) which side of the dispute the fact supports, (ii) how important the fact is for the decision (weight of 1 = minor consideration, weight of 3 = determinative), and (iii) how many times, out of a numbered list of at most 120 judge remarks of at least six words, a judge mentions discussing this fact during argument. We have coded facts from 8,372 appeals decisions: 36,564 facts or issues (18,172 decisive for the decision, 16,270 important, 2,122 minor). Note, that the model codes facts from the decision (it does not see the outcome but codes facts and judge remarks together). Linking these facts to comments during oral argument is a measure of topical overlap between discussion in argument and in the final ruling.

\subsection{Issue clusters}

To ask whether some topics carry more weight than others, we grouped the 335,467 judge remarks of at least eight words into 70 issue clusters by $k$-means on sentence embeddings, and LLM-A named each cluster and classified it as legal doctrine, facts and the record, procedure and time management, remedy, or other from its 14 most central remarks. Fifty-four clusters are substantive (legal or factual) and contain at least 1,500 hostile remarks each.

\subsection{Models}
\label{sec:models}

\paragraph{Associations} We regress the vote on the standardized gaps, court and case area fixed effects, and cluster standard errors by case. The vote variable is 1 if Judge $j$ voted for the appellant $y_{jc}$. Judge-Specific Effects To estimate judge-specific effects, we fit a Bayesian mixed effects logistic regression model \citep{seabold2010statsmodels} via variational inference. The random intercepts are the 446 judges with complete votes in all cases. The random coefficients for the hostility, pitch, and question gaps consist of judge-specific slopes for the 43 judges with at least 100 complete votes (remaining judges have one shared slope group).

\paragraph{Prediction} We fit $\ell_2$-regularized logistic regressions and gradient boosted trees \citep{ke2017lightgbm}. Cross-validation is five-fold grouped by case, to avoid partitioning the three votes on an appeal across the training and test folds \citep{roberts2017cross}. Case aggregation features relating to past votes by a judge are computed within each training fold (with an inner grouped split for the training samples). This ensures that a vote never contributes to its own prediction. We report area under the ROC curve (AUC) and accuracy at a probability threshold of 0.5 for the votes and for the cases (case outcome is the mean predicted vote for the three-judge panel, or using a separate model fit to case outcomes). Forward tests train on earlier years and test on later years. Probabilities are calibrated by fitting isotonic regression models on the inner folds \citep{niculescu2005predicting}. Attributions are computed using SHAP values on the boosted tree model \citep{lundberg2017unified}.

\paragraph{Reading the transcript} For the hidden outcome test (\cref{sec:hidden}), we fed LLM-B the full transcript (with speaker labels), the circuit, and area of the case. It returned a probability that the appellant wins the appeal, a predicted vote of each judge named in the court array of the transcript, and a one-sentence explanation. We selected LLM-B for use because its training data ends on June 2026, meaning cases decided July 2026 or after are not in its training data.

\paragraph{Retrieving a judge's similar past cases} In the retrieval condition, we represented each appeal by a short digest that included the opening portion of each side's argument along with the first substantive questions asked by the judges. These digests were embedded by a commercial text embedding model [E1], and stored in a vector database with filters. For each hidden case, and for each judge on that case's panel, we retrieved the 25 appeals heard by that judge whose appeal dates were before the hidden case was argued, which we reranked using a cross-encoder \citep{nogueira2019passage}, keeping the top three for each judge. Hidden cases were indexed without their outcomes and could not be retrieved in any condition.

\section{Validating the measurements}
\label{sec:validation}

We generate every quantity in this pipeline automatically, so all need automated validation. \Cref{tab:validation} summarizes the validation checks; here we walk through the three most important.

\begin{table}[htbp]
\centering
\caption{\textbf{Measurement checks.} Each row evaluates one pipeline module against an independent signal it did not use.}
\label{tab:validation}
\small
\begin{tabular}{@{}L{3.1cm}L{7.9cm}L{4.5cm}@{}}
\toprule
Module & Check and result & What it rules out \\
\midrule
Stance labels & Second model from another provider on 117,054 remarks: 89.1\% agreement, $\kappa=0.80$ & Labels that reflect one model's idiosyncrasies \\
Stance labels in use & Same 5,054 votes with LLM-B labels: tone-only AUC 0.660 vs 0.663; odds ratio per SD 0.567 vs 0.561 & Findings that depend on the labeler \\
Acoustic measures & Supreme Court replication, 1982--2014: pitch coefficient $-0.28$ (SE 0.07), close to the published $-0.27$ & A broken pitch pipeline \\
Speaker attribution, ground truth & Same service on 236 Supreme Court arguments with human speaker-timed transcripts: speakers separated correctly for 94\% of words; where naming succeeded (86\% of arguments), justices named with 88\% recall and 88\% precision & Gross failure of speaker separation or naming \\
Speaker attribution, circuits & Pitch of remarks by the attributed judge's sex: 2.3\% of judge-recordings and 4.8\% of remarks fall in the other sex's range & Widespread misattribution \\
Dispositions & LLM labels vs rule-based parser of decretal language: about 90\% agreement & Systematic outcome coding errors \\
Case areas & Second classifier: $\kappa=0.84$ & Unstable area labels \\
Facts relied on & Decisive facts favor the side that actually won in 82.5\% of decisions & Facts unrelated to the outcome \\
Leakage & Shuffled outcomes: case-level AUC 0.49 (real: 0.77) & Information flowing from labels to features \\
\bottomrule
\end{tabular}
\end{table}

\begin{figure}[htbp]
\centering
\includegraphics[width=\textwidth]{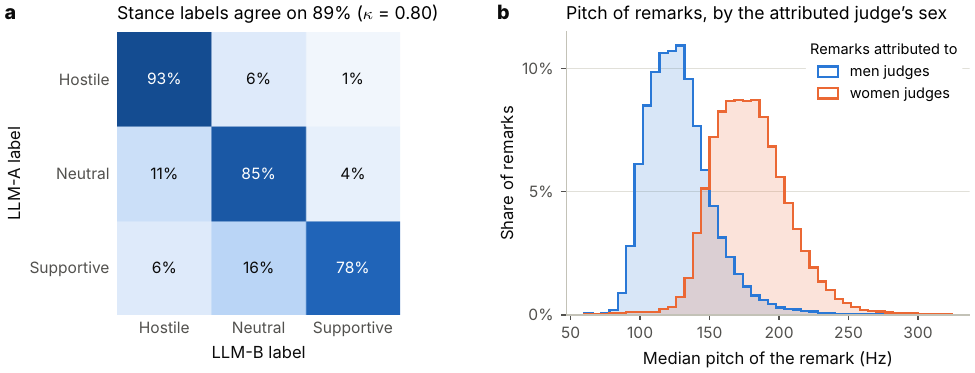}
\caption{\textbf{Two checks on the automatic measures.} (a) Proportion of agreement between the stance labels assigned by two different LM providers across 117,054 remarks from the circuit Court, row-normalized. We found considerable agreement between labels and disagreement primarily between adjacent labels. (b) Median pitch of remarks attributed to 7 women and 18 men in our set of focal judges. Voice physiology research suggests that these distributions should be distinct, and remarks falling into the ranges used by the other sex are a rough measure of misattribution.}
\label{fig:validation}
\end{figure}

\paragraph{Stance labels are not one model's opinion} LLM-B agrees with LLM-A's labels on 89.1\% of the 117,054 remarks that both models labeled, Cohen's $\kappa=0.80$ (\cref{fig:validation}a). The two models agree on the proportion of hostile remarks (53.4\% and 54.7\%) as well, and disagree mostly between the hostile and neutral classes (i.e., neither supporting nor opposing). What matters is whether conclusions are affected by labeling choices. Of 5,054 votes we have labels from both models; using only the hostility gap, LLM-A labels have AUC 0.663 and LLM-B has AUC 0.660, odds ratio per SD in hostility gap is 0.561 and 0.567. In conclusion, the choice of LLM does not affect our results.

\paragraph{The acoustic pipeline reproduces a published result} In \citet{dietrich2019emotional}, we find that a justice's relative vocal pitch to a party before the Supreme Court predicts whether that party loses. We re-computed the measure of relative pitch by recording using the full pipeline described in the methods section above and then ran the model specification from the original paper (1982--2014 terms): Our coefficient, $-0.28$ (s.e. = 0.07, $p<10^{-4}$, 3127 votes), is in line with the coefficient reported in the paper, $-0.27$. The model also controls for relative words, relative questions, relative sentiment scores, justice-party ideological alignment, whether the United States was a party to the case, and the direction of the lower court's decision. The value with all controls is $-0.20$ ($p=0.006$). In other words, this replication exercises all parts of the analytical pipeline from audio recording to regression coefficient, including issues with speaker timing, voicing criteria, and standardization across justices.

\paragraph{Speaker attribution is mostly right} In 236 SCOTUS arguments from 1982--2025 for which we have publicly available speaker-time-labeled transcripts, when told the names of the justices and lawyers, the transcription service separates 94\% of the words into the correct speakers. The service fails to name 14\% of arguments, but when it does, 88\% of the justices' words are attributed to the correct justice (with 88\% precision). In the circuits these failures would be handled by LLM-A instead (\cref{sec:measure}). A bench of nine is harder than a panel of three, and moreover we have no human labels for the circuits, so there we use a physical constraint on attribution to check it. Judges attributed to be female should have higher median pitch in their remarks than judges attributed to be male: in fact the two distributions in \cref{fig:validation}b are well separated. Only 2.3\% of judge-recordings have median pitch typical of the other sex (as do 4.8\% of individual remarks). This method is blind to errors involving two judges of the same sex, and errors in pitch tracking may cause correctly attributed remarks to lie in the other range, so it gives only a rough sense of whether this is a problem in our data. Any such errors would in any case bias our effects toward zero because a remark attributed to the wrong judge carries that judge's reaction.

\section{What judges' reactions say about their votes}
\label{sec:reactions}

\begin{figure}[htbp]
\centering
\includegraphics[width=\textwidth]{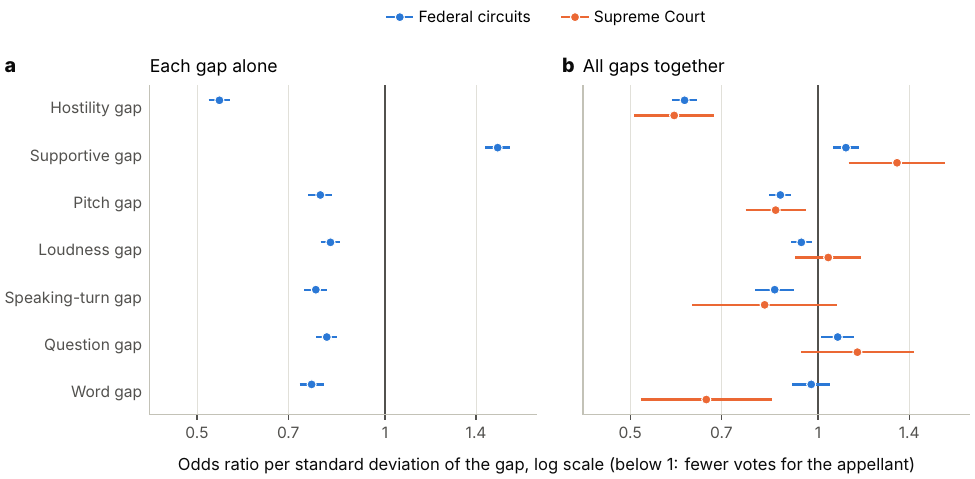}
\caption{\textbf{Every signal points the same way alone; stance and pitch survive together.} Odds ratios per standard deviation of gaps between each pair of judges in logistic regressions of a judge's vote including fixed effects for court and area of law (horizontal lines 95\% confidence intervals, clustered standard errors by case) (a) Regressions of each gap alone. Federal Circuit Courts: 16,996 to 23,347 votes depending on regression (b) Regressions of all gaps together. Federal Circuit Courts: 16,927 votes. Supreme Court: 1,928 justice votes, 303 cases.}
\label{fig:effects}
\end{figure}

Associations We begin by looking at associations, that is, how does the judge's treatment of the different parties relate to his vote? All estimates are done holding the court and the area of the case fixed. See \Cref{tab:assoc}, \cref{fig:effects} for estimates.

\begin{table}[htbp]
\centering
\caption{\textbf{Reactions and votes.} Odds ratios for one standard deviation shift in gap (in favor of appellant/appellee). Logistic regressions with fixed effects for court and case area (``alone'' and ``together'') and judge (``hierarchical''), standard errors clustered by case. Estimates for Supreme Court use petitioner minus respondent and include all signals. $^{*}p<0.05$, $^{**}p<0.01$, $^{***}p<0.001$.}
\label{tab:assoc}
\small
\begin{tabular}{@{}lllll@{}}
\toprule
& \multicolumn{3}{c}{Federal circuits} & Supreme Court \\
\cmidrule(lr){2-4}\cmidrule(l){5-5}
Gap & Alone & Together & Hierarchical & Together \\
\midrule
\rowcolor{rowtint} Hostility (share of hostile remarks) & 0.543$^{***}$ & 0.611$^{***}$ & 0.556 & 0.588$^{***}$ \\
Support (share of supportive remarks) & 1.516$^{***}$ & 1.108$^{***}$ & 1.114 & 1.338$^{**}$ \\
\rowcolor{rowtint} Pitch (SD within judge) & 0.788$^{***}$ & 0.870$^{***}$ & 0.859 & 0.855$^{**}$ \\
Loudness (SD within judge) & 0.818$^{***}$ & 0.940$^{**}$ & 0.937 & 1.038 \\
Speaking turns & 0.775$^{***}$ & 0.852$^{***}$ & 0.861 & 0.821 \\
Questions & 0.807$^{***}$ & 1.075$^{*}$ & 1.039 & 1.156 \\
Words & 0.763$^{***}$ & 0.975 & 0.968 & 0.662$^{***}$ \\
\midrule
Votes & 16,996--23,347 & 16,927 & 16,927 & 1,928 \\
\bottomrule
\end{tabular}
\end{table}

\subsection{Hostility dominates, and pitch adds to it}

Not surprisingly, the results are consistent. For each separate measure of attention, the side to whom the judge devotes more words, questions, speaking turns, hostility, vocal pitch, or volume is less likely to obtain that judge's vote: \cref{fig:effects}a. This was also the result for questions and vocal pitch in the Supreme Court literature. We find these results for the courts of appeals with odds ratios ranging from 0.54 to 0.82 for each standard deviation of attention received.

Taken together, the measures are distinguishable (\cref{fig:effects}b). The differences in hostility have the most information in them - judges who express one standard deviation more hostility toward the appellant than to the appellee are 39\% less likely to vote for the appellant (odds ratio = 0.611 $p<10^{-90}$). In probability space, judges in the least hostile decile toward the appellant vote for the appellant 62\% of the time, compared with 18\% of the time among judges in the most hostile decile (\cref{fig:teaser}b). Being more supportive toward the appellant is a separate source of information (1.108). Pitch also tells us something even when we have the stance labels: judges who speak to the appellant with a pitch one standard deviation higher than to the appellee are 13\% less likely (odds) to vote for the appellant (0.870 $p=2\times10^{-11}$). Loudness and speaking turns have smaller effects.

Conditional on stance, the coefficients for the number of questions and words tend to drop in significance; the coefficient on questions is, if anything, slightly positive. We take this to mean that questions themselves are not informative, the type of question is. Parties asked tough questions do not do worse than the parties that do the asking (asked tough but sympathetic questions the situation is not any different).

\paragraph{The same pattern at the Supreme Court} Rerunning the same pipeline on the five focal justices' cases yields near-identical coefficients for the difference in hostility and the difference in pitch: 0.588 and 0.855, respectively ($p=0.006$). But two characteristics shift: the odds ratio for supportive utterances increases significantly (1.338), and, somewhat to our surprise, our measure of the number of words said to each litigant retains some relevance (0.662), which is consistent with other research on how justices talk longer to the side they are against \citep{epstein2010inferring}. The changes to hostility and pitch are not explainable through differences in justices' ideologies toward the parties either: we also estimated a model in which we include the ideological distance between the justice and the petitioner in addition to the differences in hostility, pitch, and questions asked. Here, the odds ratios are 0.468 and 0.835 respectively for the hostility and pitch gaps.

\subsection{Every focal judge shows the pattern, to different degrees}

\begin{figure}[htbp]
\centering
\includegraphics[width=\textwidth]{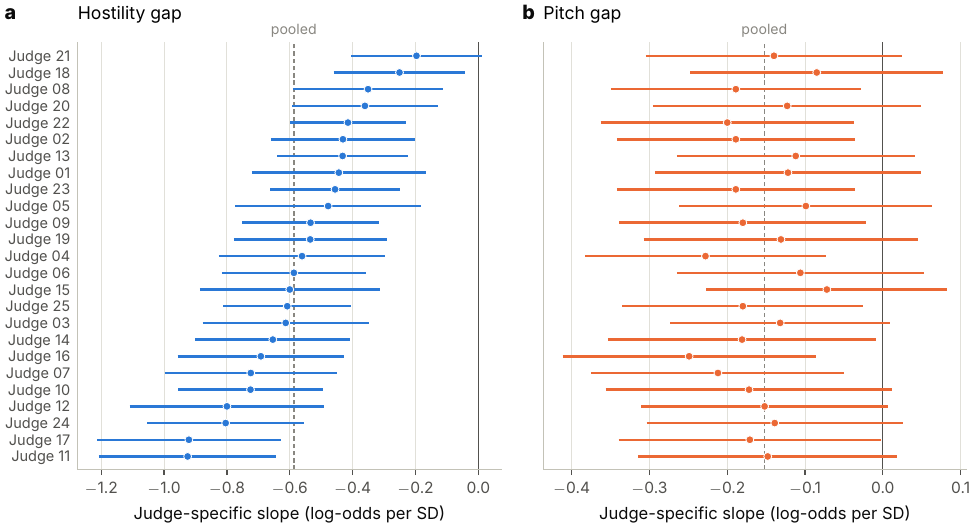}
\caption{\textbf{Judge-specific effects.} Posterior means and 95\% intervals of judge-specific slopes for judge-specific slope hierarchical logistic regression model with judge-specific intercepts and slopes (on the log-odds scale, standard deviation units). Shown are the 25 judges in our analyses in random label order and then sorted by hostility slope. Dashed line denotes pooled effect.}
\label{fig:judges}
\end{figure}

Although the pooled model tells us that the link between hostile questioning and the case outcome is stable, it does not take account of the possibility that some judges do not use hostility to telegraph votes at all. Each judge with at least 100 complete votes \cref{fig:judges} has a separate slope estimated by the hierarchical model. For all 25 focal judges, the slope of hostility is negative, and for 24 the 95\% credible interval excludes zero. The largest slope is $-0.20$ log-odds of reversal per one standard deviation increase in hostile questioning (Judge 21) and the smallest is $-0.93$ (Judge 11). The estimated variance across judges in the slope of hostility is a standard deviation of 0.23, or two-fifths of the pooled effect of $-0.59$. In short, some judges telegraph votes through hostile questioning more than four times as much as others.

Pitch slopes are smaller and more uniform (pooled $-0.15$, between-judge standard deviation 0.10); they are negative for every focal judge, and the 95\% interval excludes zero for 11 of them. Judge-by-judge discrimination tells the same story. The hostility gap alone separates a judge's votes for and against the appellant with an AUC whose 95\% interval excludes 0.5 for 24 of the 25 judges, the pitch gap does so for 17, and the question gap for 15 (\cref{app:judges}).

\paragraph{Justices} We fit multiple logistic regression models with argument signals, vote, and ideology as predictors to each of the five justices. These models achieve area under the curve scores from 0.63 (Justice B) to 0.80 (Justice E). Similarly, in terms of hostility we find accuracy scores from 0.62 to 0.77 across the justices (with confidence intervals above 0.5 for all justices). The pitch signal is helpful for two of the five justices (Justices A and E). The most inscrutable justice (Justice B) has a pitch accuracy below 0.5 and is the only one of the five with this property.

\section{Audio versus transcript}
\label{sec:audio}

Pitch (whether or not significant by the standards of \cref{tab:assoc}) contributes little information beyond what is provided by words. How much do the channels add to the explanatory power of a model? We fit models that contain terms for only one of the channels of communication at a time, using the same set of 16,927 complete votes and five-fold cross-validation grouped by case \cref{tab:channels}.

\paragraph{Stance carries most of the information} Together, these two stance gaps achieve AUCs of 0.673 (vote level) and 0.748 (case level). Counts of words, questions, and turns achieve AUCs of 0.617 (vote) and 0.686 (case), while counts of voice achieve 0.589 (vote) and 0.613 (case), comparable to the court and case area baselines. Using all three channels of analysis in addition to court, area, and judges' records results in an AUC of 0.699 (or 0.703 if we use gradient boosted trees).

\begin{table}[htbp]
\centering
\caption{\textbf{What each channel predicts.} Cross-validated AUC and accuracy of the classification performance of the judge's vote and case outcome (the mean of the predicted votes by the three judges on a panel), for the 16,927 votes where all measures are available. Logistic regression unless specified. Note that predicting a vote for the Appellee is correct 64.2\% of the time in these votes and 65.5\% of the time for the outcome of appeals.}
\label{tab:channels}
\small
\begin{tabular}{@{}lcccc@{}}
\toprule
& \multicolumn{2}{c}{Vote} & \multicolumn{2}{c}{Case} \\
\cmidrule(lr){2-3}\cmidrule(l){4-5}
Information used & AUC $\uparrow$ & Acc.\ (\%) $\uparrow$ & AUC $\uparrow$ & Acc.\ (\%) $\uparrow$ \\
\midrule
Court and case area & 0.592 & 63.8 & 0.598 & 65.5 \\
\quad + judge's past votes & 0.595 & 64.2 & 0.603 & 65.9 \\
\addlinespace
Voice only (pitch, loudness) & 0.589 & 64.0 & 0.613 & 65.7 \\
Words, questions, and turns only & 0.617 & 64.9 & 0.686 & 66.5 \\
Stance only & 0.673 & 67.6 & 0.748 & 70.3 \\
Transcript (words, questions, turns, stance) & 0.678 & 68.0 & 0.757 & 70.8 \\
\rowcolor{rowtint} Transcript + voice & 0.682 & 68.0 & 0.757 & 71.1 \\
\addlinespace
Everything & 0.699 & 68.6 & 0.754 & 71.9 \\
Everything, gradient-boosted trees & 0.703 & 68.5 & 0.766 & 72.5 \\
\bottomrule
\end{tabular}
\end{table}

\begin{figure}[htbp]
\centering
\includegraphics[width=\textwidth]{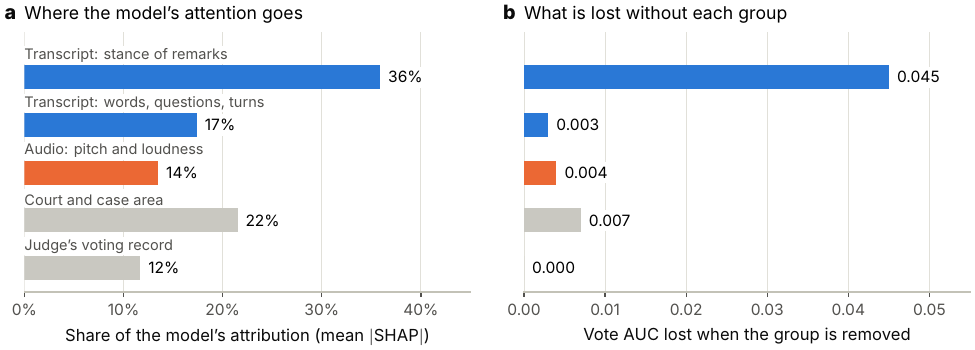}
\caption{\textbf{Stance carries the signal; voice adds little that is unique.} (a) We partition feature attribution in our vote model across feature groups by summing mean absolute SHAP values across the 16,927 votes with complete information. (b) Reduction in cross-validated vote AUC when dropping each feature group from our full logistic vote model (AUC=0.699).}
\label{fig:weights}
\end{figure}

\paragraph{Voice adds little on top of the transcript} Adding pitch and loudness measures to the transcript-based measures increases vote AUC from 0.678 to 0.682, with no change to case AUC (0.757). Removing these measures from the full model has an effect on vote AUC of only 0.004, compared to 0.045 for stance measures removed (\cref{fig:weights}b). The tree model's attributions show a similar order of contribution, with voice measures accounting for 14\% of votes (\cref{fig:weights}a). Our measurement of `unique contribution' differs from attribution because we attribute to each feature only what is not shared with others due to correlation. The model uses pitch, but most of what it learns from pitch, it can learn from other features.

\paragraph{Pitch is weak, not a copy of the words} However, the additional information carried by the pitch gap should not be interpreted as the pitch gap repeating information in the transcript. We find that the pitch gap is only weakly correlated with the hostility gap ($r=0.14$) and weakly correlated (between 0.13 and 0.17) with the words, questions and turns gaps ($r$). For the 12\% of votes for which the judge's hostility towards the two applicants is balanced (the hostility gap is within $\pm0.05$), the hostility gap does not provide information (AUC = 0.51) but the pitch gap does provide information (AUC = 0.56). The amount of additional information added by the pitch gap is surprisingly small given how distinct this measure is from other measures. This is because the pitch gap is only a weak signal: when we use the pitch gap alone to predict votes, the AUC is 0.585 compared to 0.670 for the hostility gap. Additionally, part of the information the pitch gap contains is already in the transcript measures: the coefficient of the pitch gap decreases by about two-fifths when we include the other measures ($-0.24$ vs. $-0.14$ log-odds per standard deviation).

\paragraph{A language model gains nothing from the audio either} In our hidden-outcome test \cref{sec:hidden} we supplied LLM-B with the judge summaries in addition to the transcript. These summaries gave the pitch, loudness, speech rate, and amount of interruptions (all relative to that judge's voice) of each judge to each side. It also received the single sentence description of the published result that the judges spoke at a higher pitch to the side that they will vote against. The AUC improved from 0.874 to 0.870 ($-0.004$, 95\% CI $-0.017$--$0.009$), and accuracy from 79.9\% to 80.6\%. Cross-validated combination of the prediction of the model when it sees only the transcript with the measure of the voice signals gives 0.865. So whatever the measure of voice signals adds to counts of the words, they are additions that our model already gets when it reads the text of the words.

\paragraph{The Supreme Court shows the same ordering} The AUC of the vote classifier that takes only voice as input is 0.553 compared to 0.730 for stance and 0.703 for the counts of words, questions and turns. With all three features together the AUC is 0.751. Count features are more informative in this setting (AUC 0.703) than in the circuits (AUC 0.617), consistent with results that justices talk longer to the side they are opposed to \citep{epstein2010inferring}.

\section{Calling outcomes from the argument}
\label{sec:prediction}

The associations in \cref{sec:reactions} are sufficiently strong to be relevant for prediction. In this section we address how much predictive power is gained relative to knowledge before the argument, whether the associations persist in subsequent years, how early in the argument the predicted outcome becomes clear, and the accuracy of the probabilities we predict.

\subsection{The argument adds more than everything known before it}

\begin{figure}[htbp]
\centering
\includegraphics[width=\textwidth]{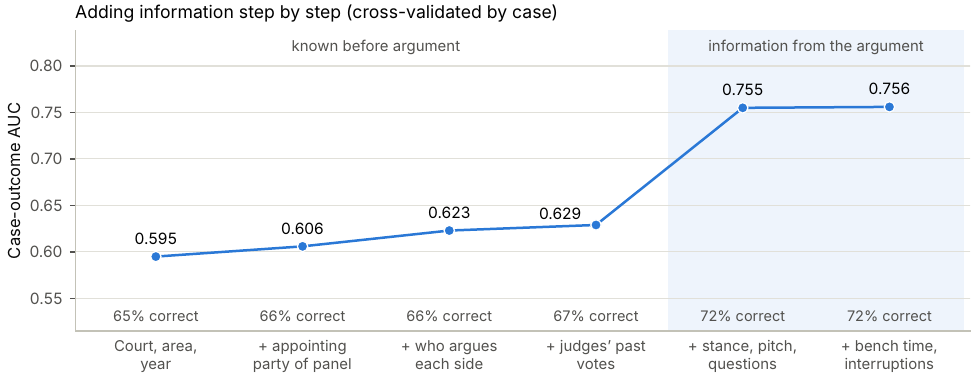}
\caption{\textbf{The argument carries most of the information.} Accuracy (AUC) of case outcome prediction with the cumulative addition of information, according to averaged vote models based on gradient boosting. Five-fold cross-validation (cases in different folds). Based on all votes (23,347) in 8,581 appeals. Accuracy at 0.5 threshold given above labels. Predicting affirmance always would achieve 65.5\% accuracy.}
\label{fig:ladder}
\end{figure}

Information that is available to the model before the argument has only a modest predictive power \cref{fig:ladder}. A model that knows the court, case area and year of the decision has a case AUC of 0.595. If it additionally knows which party appointed the judges of the court panel, which types of lawyers represent each side and all past votes by each judge in the panel the case AUC is 0.629 and the accuracy is 66.7\% (up from 64.9\%). Including the stance, pitch and question gaps improves the case AUC to 0.755 and the accuracy to 72.0\%. A model that can only use signals from the argument to make a prediction (no prior information at all) has a case AUC of 0.735. The argument signals therefore provide more information about the outcome than all the information that was available before the argument.

\paragraph{The flow of the argument helps at the level of votes} Interruptions of judges, rate and latency of speech, the judge's share of each side's time, vocal reactions of lawyers to hostile questions and rebuttal improve the vote AUC from 0.706 to 0.740 but leave the case AUC nearly unchanged (from 0.755 to 0.756). A number of these predictors, including the best one, measure entire bench rather than an individual judge. They can help us to predict votes of a given judge based on the behavior of the whole bench. Since on the case level we average votes of the judges, this is already being captured in our model.

\begin{table}[htbp]
\centering
\caption{\textbf{The flow of the argument.} Odds Ratios for a One Standard Deviation Change of Each Variable for Judge's Vote Alone in Specification and then with the Seven Gaps of \cref{tab:assoc}; Court and Case Area Fixed Effects, Standard Errors Clustered at Case Level. Notes: Gaps for the appellant and appellee are appellant minus appellee speech. Bench Share is the fraction of words uttered while appellant is at lectern by the Judges. Reaction to Hostile is lawyer's speech after hostile question minus lawyer's speech after neutral question. $^{*}p<0.05$; $^{**}p<0.01$; $^{***}p<0.001$.}
\label{tab:dynamics}
\small
\begin{tabular}{@{}lll@{}}
\toprule
Gap & Alone & With stance, pitch, and counts \\
\midrule
\rowcolor{rowtint} Bench share of the side's time & 0.475$^{***}$ & 0.522$^{***}$ \\
Interruptions by the judge & 0.731$^{***}$ & 0.906$^{**}$ \\
Judge's speech rate & 0.931$^{***}$ & 0.995 \\
Judge's response latency & 1.098$^{***}$ & 1.026 \\
Lawyer's pitch after hostile questions & 0.931$^{**}$ & 0.963 \\
Lawyer's speech rate after hostile questions & 1.023 & 1.015 \\
\midrule
Votes & 15,116--23,347 & 15,116 \\
\bottomrule
\end{tabular}
\end{table}

Ratio of judge time: The fraction of the argument on the side to which the lawyers belong that is spoken by the bench is the single most valuable item on our shopping list \cref{tab:dynamics}. If a side loses half its allotted time to the speech of the court, its odds of winning drop sharply: the odds ratio per standard deviation of this variable is 0.475 alone and 0.522 with stance, pitch, and counts in the model. Interruptions go the same way but lose their significance once the stance variables are included. Counters and rising pitch: Judges that reply quickly to a lawyer, and lawyers that rise in pitch after a hostile question, lose in univariate models but add no information beyond judges' stance and pitch.

\subsection{The gain holds out of sample and forward in time}

\begin{table}[htbp]
\centering
\caption{\textbf{Predicting case outcomes.} AUC for appellant winning and percentage correct for appellant winning across three protocol types: cross-validation by case (five-fold); forward test, trained only on earlier arguments; and full model trained on all but final argument in each case. ``Everything'' includes information about the court, case area, and gaps in argument, aggregated over the panel. Full case includes also year, composition of parties on panel, lawyers for parties and argument dynamics. Baseline is always predicts affirmed.}
\label{tab:prediction}
\small
\begin{tabular}{@{}lccc@{}}
\toprule
Model & AUC $\uparrow$ & Acc.\ (\%) $\uparrow$ & Baseline acc.\ (\%) \\
\midrule
\multicolumn{4}{@{}l}{\footnotesize\itshape Cross-validated, 8,581 appeals} \\
\quad Court and case area & 0.600 & 65.5 & 65.5 \\
\quad Argument gaps only & 0.735 & 72.3 & 65.5 \\
\quad Everything, logistic & 0.747 & 72.7 & 65.5 \\
\quad Everything, gradient-boosted trees & 0.758 & 73.1 & 65.5 \\
\rowcolor{rowtint} \quad Full case model, gradient-boosted trees & 0.782 & 74.1 & 65.5 \\
\addlinespace
\multicolumn{4}{@{}l}{\footnotesize\itshape Trained on 2007--2021, tested on 2022--2026, 4,245 appeals} \\
\quad Court and case area & 0.608 & 67.2 & 67.8 \\
\quad Everything, logistic & 0.745 & 73.7 & 67.8 \\
\quad Everything, gradient-boosted trees & 0.755 & 73.5 & 67.8 \\
\addlinespace
\multicolumn{4}{@{}l}{\footnotesize\itshape Trained on 2007--2025, tested on 2026, 389 appeals} \\
\quad Argument gaps only, logistic & 0.798 & 73.8 & 66.1 \\
\bottomrule
\end{tabular}
\end{table}

\begin{figure}[htbp]
\centering
\includegraphics[width=\textwidth]{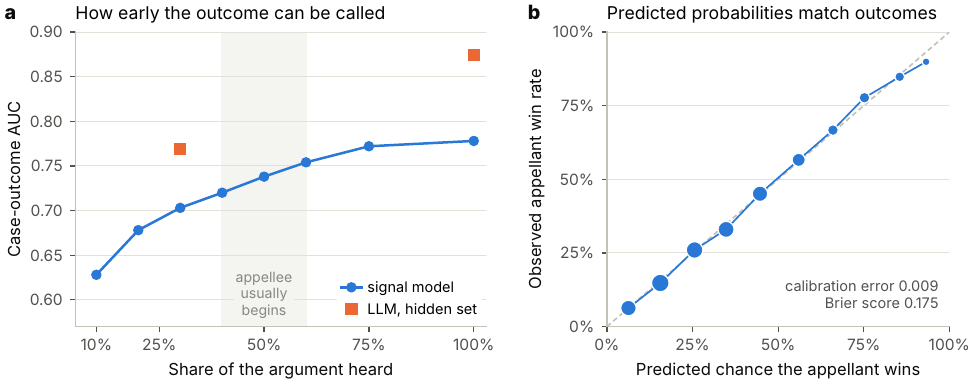}
\caption{\textbf{Outcomes are visible early, and predicted probabilities can be read at face value.} AUC for predicting case outcome from a case-level model seeing the court, case area, and bench reactions at every point in the argument. n=8,581 appeals, five-fold cross-validation. Shaded region shows the point where appellee's lawyer generally starts their argument. Squares mark performance of LLM-B shown the first 30\% of the argument and the entire argument of 279 ``hidden-outcome'' appeals (\cref{sec:hidden}); note different, and smaller, set of appeals. Reliability curve for the calibrated full case model. Average probability predicted by our model against the observed rate of appellant win in ten bins (area of marker is proportional to the number of appeals in the bin).}
\label{fig:early}
\end{figure}

Prediction performance does not require data reuse or cross-fitting through mixing years. Under a grouped cross-validation approach \cref{tab:prediction}, using a case-level model of court, area, and gaps in argument we achieve an AUC of 0.758 and 73.1\% accuracy against a null baseline that predicts affirmance for all appeals of 65.5\%. Using only appeals argued through 2021 for training and the 4,245 appeals argued from 2022 through 2026 for testing, the same model achieves an AUC of 0.755 and 73.5\% accuracy, against a null baseline of 67.8\%. Using a logistic model of only the seven argument gaps, trained on appeals through 2025 and tested on the 389 appeals argued in 2026, we achieve an AUC of 0.798. Using a full model of the appeal including year of argument, the political party composition of the panel, the lawyers, and the dynamics of the argument we achieve the best cross-validated performance of an AUC of 0.782 and 74.1\% accuracy. In this model, the difference in justices' hostility to the parties accounts for 32\% of the average absolute contribution to predictions, time on the bench and questions 24\%, information available before the argument 13\%, and voice 8\%.

\paragraph{Prediction is easiest where hostility is most telling} By area of law, the cross-validated vote AUC is between 0.716 (business and commercial appeals) and 0.608 (immigration) while the cross-validated case AUC is between 0.779 and 0.675. In between are civil rights and employment appeals (case AUC of 0.685) and criminal appeals (0.676). This ordering matches that for the strength of the association between hostility and voting against the appellant's client (odds ratio per standard deviation is 0.536 for business and commercial appeals and 0.769 for immigration cases).

\subsection{How early, and how confident}

\paragraph{Most of the signal arrives while the appellant's lawyer is still speaking} Suppose we have a predictive model at the case level of the bench's reactions so far (with the court and the case area). At the end of the first tenth of the argument, after three minutes on average (for a median length of 31 minutes), our signal model gets an AUC of 0.628 - about what you already know before argument even begins (0.629). But at the 30\% point - where the attorney for the appellee has just begun in 2\% of all the appeals - we get an AUC of 0.703, and 0.778 at the end. \cref{fig:early}a Thus the treatment of the appellant's attorney gets most of what the court is going to tell us. Curiously, using an LLM to read only the first 30\% of a transcript does better (AUC = 0.769) on the appeals where we withheld the outcome.

\paragraph{Calibrated probabilities make confident calls usable} Given isotonic calibration fit to the inner folds, the full-case model has Expected Calibration Error 0.009 and Brier score 0.1747 (\cref{fig:early}b), down from 0.032 and 0.1753. We note that the full-case model gives an appellant no better than a 20\% chance in 32.4\% of appeals and that it is correct on 88.8\% of those. It gives an appellant a chance of 80\% or more in 4.2\% of appeals and is correct in 85.8\% of those. Affirmance calls are frequently made with high confidence, but reversal calls are rarely, given the underlying base rate.

\section{Calling hidden outcomes after the model's training data}
\label{sec:hidden}

Cross-validation on decided appeals leaves one problem open for a language model: it may know how a published case came out. We therefore built a test in which no method could know the outcome, and used it to compare the transcript with every other source of information we have.

\subsection{Design}

To create our test set, we select the 279 appeals from our sample that were decided after the end of LLM-B's reported training data (between July 1 and September 29, 2026). Approximately 80\% of them were argued before the end of LLM-B's training data; thus, the arguments to the appeals may have been publicly available to the LLM. However, the decisions were not published until after the end of the LLM's training data. The appellant prevails in 35.1\% of the test appeals (i.e., always predicting affirmance will be accurate 64.9\% of the time). Appeals from all seven courts and four areas are included in the test set.

\begin{figure}[htbp]
\centering
\includegraphics[width=\textwidth]{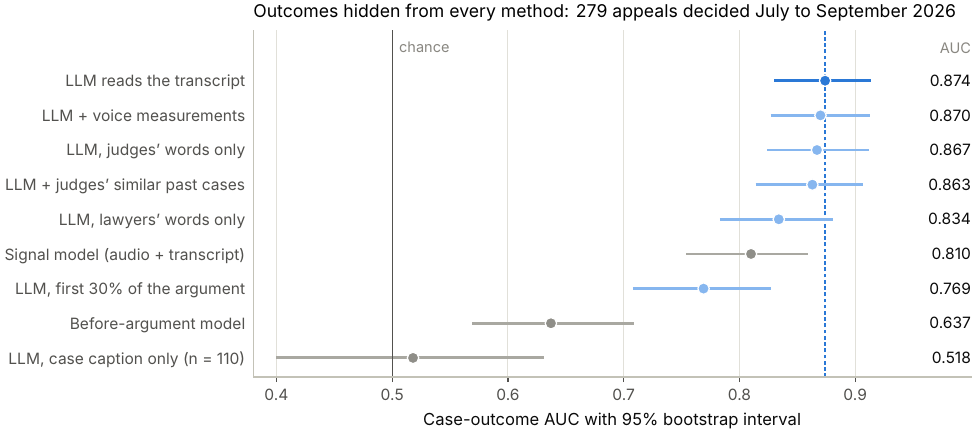}
\caption{\textbf{Hidden outcomes, decided after the model's training data.} Data are AUC values (plus 95\% bootstrap confidence intervals) on the period July to September 2026, in which 279 appeals were decided. The dotted line shows LLM-B being presented the transcript. ``signal model'' refers to the full case model of \cref{sec:prediction} trained on previous appeals. 110 of the appeals were also fed to a probe which had only access to the appeal caption.}
\label{fig:hidden}
\end{figure}

In our main condition, we give LLM-B the speaker-labeled transcript, circuit and case area and ask it to generate a probability that the appellant wins, a prediction of each judge's vote and a single-sentence reason. Transcripts exceeding 12,000 words were truncated in 1.8\% of appeals. Other conditions also varied one element of the case or transcript at a time: Adding each judge's voice summary from \cref{sec:audio}; Adding three cases argued previously by each judge that we estimate to be most similar (see \cref{sec:models} for details) along with that judge's vote in each; Only words spoken by judges: all lawyers' turns replaced by their length; Only words spoken by lawyers: all judges' turns replaced by their length; Only the first 30\% of the argument; And finally only the case caption (to assess memorization). We compare these conditions with a model trained on the information available before oral argument (which includes the vote of the assigned judge) and with our full-case model from \cref{sec:prediction} - both trained only on appeals decided before 1st July 2026. The full set of conditions and their results is given in \Cref{tab:hidden}, and plotted in \cref{fig:hidden}. Intervals are based on 1,000 bootstrap resamples of appeals (difference estimates based on the same resamples).

\begin{table}[htbp]
\centering
\caption{\textbf{Hidden-outcome test.} 279 appeals decided after LLM-B's training data, outcomes hidden from every method. $\Delta$AUC is the paired difference from LLM-B reading the transcript, with 95\% bootstrap intervals. The before-argument model uses the court, case area, year, panel composition, and lawyers; the full case model adds the argument signals (\cref{sec:prediction}); both were trained on appeals decided before July 2026. The caption-only probe covers 110 of the appeals. Always predicting affirmance is correct for 64.9\%.}
\label{tab:hidden}
\small
\setlength{\tabcolsep}{4.5pt}
\begin{tabular}{@{}lllll@{}}
\toprule
Method & AUC [95\% CI] $\uparrow$ & Acc.\ (\%) $\uparrow$ & Brier $\downarrow$ & $\Delta$AUC [95\% CI] \\
\midrule
Before-argument model & 0.637 [0.569, 0.709] & 69.2 & -- & \\
Full case model & 0.810 [0.754, 0.859] & 76.0 & 0.166 & $-0.063$ [$-0.112$, $-0.019$] \\
\addlinespace
\rowcolor{rowtint} LLM-B reads the transcript & 0.874 [0.830, 0.914] & 79.9 & 0.139 & \\
\quad + voice measurements & 0.870 [0.827, 0.913] & 80.6 & 0.139 & $-0.004$ [$-0.017$, $0.009$] \\
\quad + judges' similar past appeals & 0.863 [0.814, 0.907] & 78.9 & 0.144 & $-0.010$ [$-0.024$, $0.002$] \\
\quad judges' words only & 0.867 [0.824, 0.912] & 77.4 & 0.146 & $-0.006$ [$-0.027$, $0.017$] \\
\quad lawyers' words only & 0.834 [0.783, 0.881] & 79.6 & 0.155 & $-0.039$ [$-0.070$, $-0.010$] \\
\quad first 30\% of the argument & 0.769 [0.708, 0.827] & 75.6 & 0.180 & $-0.107$ [$-0.160$, $-0.055$] \\
\quad case caption only & 0.518 [0.400, 0.631] & 66.4 & 0.233 & \\
\bottomrule
\end{tabular}
\end{table}

\subsection{The transcript alone calls four in five outcomes}

LLM-B, reading the appeal transcript, calls the outcome correctly on 79.9\% of appeals, with an area under the receiver operating characteristic curve (AUC) of 0.874 and a Brier score (mean squared error of predicted probability and outcome) of 0.139 \cref{tab:hidden,fig:hidden}. It is quite decisive in its predictions: in 27\% of appeals it predicts that the appellant has less than 20\% of chance to win and in 4\%, it predicts over 80\%. LLM-B can also predict individual votes of the judges: it calls the outcome of 77.1\% of the 734 individual judge votes it named correctly (including 14 of 31 dissents). There is little information for prediction in these appeals prior to the oral argument (AUC 0.637, accuracy 69.2\%), and a model of our full case information, trained only on prior appeals, achieves 0.810 and 76.0\%. The AUC is 0.063 (95\% interval 0.017 to 0.111) higher on the same earlier test set for the language model than the case model. Combining the two via a cross-validated logistic stacker model (AUC 0.867), or averaging predictions over all conditions (AUC 0.870), does not add predictive power over the transcript alone.

\paragraph{The judges' words carry nearly all of it} Removing the words from lawyers almost did not affect our model's performance (AUC 0.867, AUC difference $-0.006$, $-0.027$ - $0.017$). Removing the words from judges lowered the performance significantly by 0.039 AUC. The words from lawyers still provide a lot of signal to our model (AUC 0.834), which is probably caused by lawyers repeating, conceding or answering questions from judges. Looking at the first 30\% of the argument lowers the AUC by 0.107 but still our model performs considerably above chance level at 75.6\% accuracy, while always predicting affirm has only 64.9\% accuracy.

\paragraph{Neither voice nor a judge's past cases help} Adding the voice summary changes nothing (\cref{sec:audio}). Adding each judge's three most similar earlier appeals, with the judge's vote in each, lowers the AUC slightly (0.863; difference $-0.010$, interval $-0.024$ to $0.002$). The retrieval itself behaved as intended: 96.9\% of the 2,140 retrieved appeals came from the same case area, and the reranker replaced 41\% of the dense retriever's top three. On a 119-appeal subset run with a second, smaller retrieval configuration, the result was the same (AUC 0.825 and 0.818 for the two configurations, against 0.840 without retrieval). Once the model has heard the argument, a judge's record in similar cases adds nothing, consistent with the small gain from judges' past votes in \cref{fig:ladder}.

\begin{figure}[htbp]
\centering
\includegraphics[width=\textwidth]{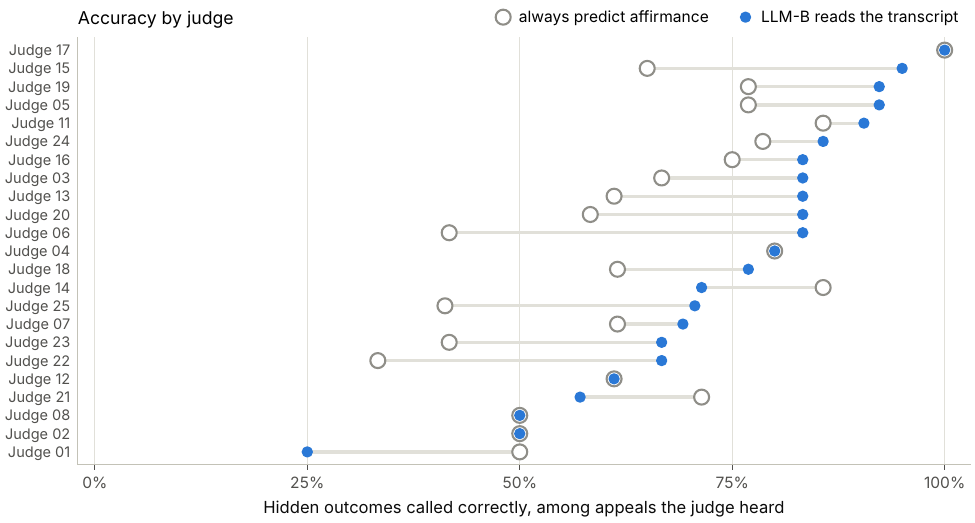}
\caption{\textbf{Hidden outcomes by judge.} Share of appeals with hidden outcomes that are called correctly by LLM-B reading only the transcript (blue dot), as well as correctly called by always answering affirmance (grey ring). We plot results for the 23 focal judges that have at least four appeals out of a total of 279 (range 4 to 26 appeals per judge). If both dots coincide, the blue dot is within the grey ring. Focal judges are sorted by LLM-B accuracy on their appeals (an appeal is assigned to each focal judge on the panel hearing it).}
\label{fig:hidden_judges}
\end{figure}

\paragraph{Accuracy varies across judges} We report results for the 23 focal judges who heard at least four of our hidden appeals. For 15, the logistic model's accuracy exceeds a baseline of always predicting affirmance, ties for 5, and comes up short for 3 \cref{fig:hidden_judges}. The numbers are small (4--26 appeals per judge), so these data should be regarded as descriptive. They hint that the transcript test, like the pooled association, is not driven by a handful of highly readable judges.

\subsection{The model reads the argument rather than remembering the case}

The model is performing well because it is analyzing the argument transcript, and not drawing on its memory of the outcome. When given only the ``caption'' of an appeal which we withheld from it (the parties' names, the docket number, the circuit and the area of law), it performs at chance level (AUC = 0.518 on 110 withheld appeals) and does not ``claim to know'' any of the withheld appeals. When given the captions of 180 appeals decided from 2023 to 2025 (within its training period), it is much better than chance (AUC = 0.620) and claims to know 11.1\% of these appeals. The model certainly does remember some old case outcomes (so evaluating it on pre-cutoff appeals would be an overstatement of its abilities), but after the cutoff date it does not. The transcript explains 0.874.

\paragraph{The model relies on the exchanges about decisive facts, but not only on them} Next we removed remarks by the judge that he/she considered relevant to the ``decisive'' facts in the court decision from the transcript of a random sample of 59 hidden appeals with decisions \cref{sec:facts}. We removed either the actual remarks concerning the decisive facts or an equivalent number of randomly selected remarks by the judge. (On average there were 11.5 such remarks per case.) Removing actual remarks concerning the decisive facts lowered the model's probability of the actual outcome from 0.681 to 0.668 while removing randomly selected remarks raised it to 0.688. The difference is $-0.020$ (95\% interval: $-0.039$ to $-0.002$). The removal had no effect on accuracy (76.3\% in both conditions). Although exchanges concerning the decisive facts matter, there is enough redundancy in the rest of the argument that removing such exchanges rarely reverses a decision.

\section{Do judges signal the facts that decide the case?}
\label{sec:facts}

Judges might dislike some side of the case because of the style of its lawyer, the weakness of a legal argument or the facts the case will turn on. By linking reasons for a decision to its arguments we can disentangle these. In this section we use 8372 decisions where the decision opinion was long enough for us to be able to code its reasons \cref{sec:measure}. The ``links'' were drawn by a model that had seen both texts, so they represent topical overlap between the texts; the stances of the remarks are instead taken from the other part of the model, which was never shown a decision. As a sanity check of this, 82.5\% of the time, the facts given by the court as being decisive favoured the side that actually won the case.

\begin{figure}[htbp]
\centering
\includegraphics[width=\textwidth]{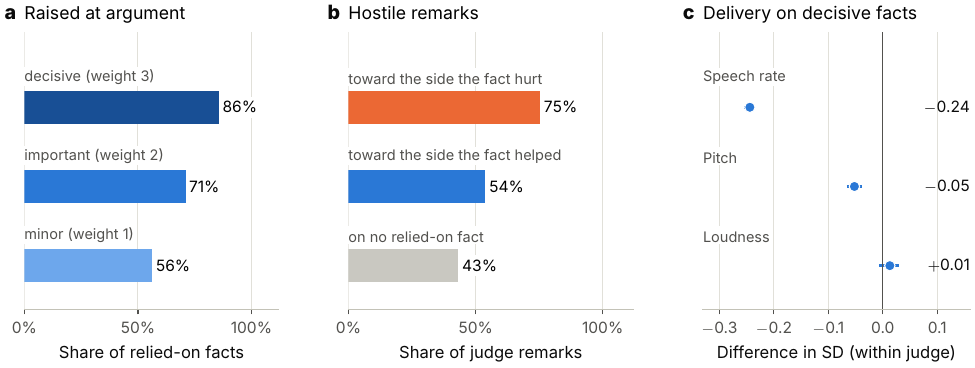}
\caption{\textbf{Judges raise and press the facts that decide the case.} Notes: (a) For the share of the facts upon which the court relied that were discussed by at least one judge at oral argument, shown by the weight the court placed on them. There are 36,564 relied-upon facts in 8,372 decisions. (b) For the share of hostile remarks made by judges concerning relied-upon facts, distinguished by whether the judge's remarks were hostile to the side of the appeal disadvantaged or advantaged by the fact, and all remarks concerning facts upon which the court did not rely. (c) For the manner in which remarks are made about the facts that were most decisive to the court's decision relative to remarks about facts upon which the court did not rely, in standard deviations within judge, with 95\% confidence intervals from a bootstrap over appeals.}
\label{fig:facts}
\end{figure}

\paragraph{Judges raise what will decide the case} The more important a fact is to the outcome, the more likely judges are to have raised it at argument. 56.4\% of facts that judges treat as ``minor'' are discussed in a judge remark at least once. For facts classified as ``important,'' this figure increases to 71.0\%, and for facts classified as ``decisive,'' it reaches 85.8\% \cref{fig:facts}a. The fact that the coder considered to be the most important---the first one listed---is raised in 93.6\% of all appeals. In terms of how much attention is given to facts, on average a ``minor'' fact elicits 2.5 judge remarks, an ``important'' one 4.0, and a ``decisive'' one 6.8 (Spearman correlation of 0.29 between fact weight and fact attention). This is the case in every area: for instance, the fraction of facts found to be decisive that were raised in a remark ranged from 82.7\% in immigration cases to 88.5\% in business and commercial cases.

\paragraph{Hostility points at the side a fact hurts} 75.4\% of remarks referring to a relied upon fact in the proceedings are hostile to the affected side (respectively, 53.8\% to the benefited side and 43.2\% of remarks that refer to no such fact) \cref{fig:facts} b. However, judges also challenge arguments from the side they ultimately reject in the court's order. Specifically, net pressure, the difference between hostile remarks against a hurt side versus a helped side, rises from 0.55 for a minor fact to 1.05 for an important one and 1.93 for a decisive one (Spearman 0.15). So, judges challenge the side that they reject with the greater emphasis the more a fact matters for the court's decision. We note that our linking model depends on the textual content of the remarks, so challenging remarks are more likely to be linked to a fact than neutral ones. If this is the case, the proportion of hostile remarks will rise on both sides of the comparison, making the 22 point difference between them more robust.

\begin{figure}[htbp]
\centering
\includegraphics[width=\textwidth]{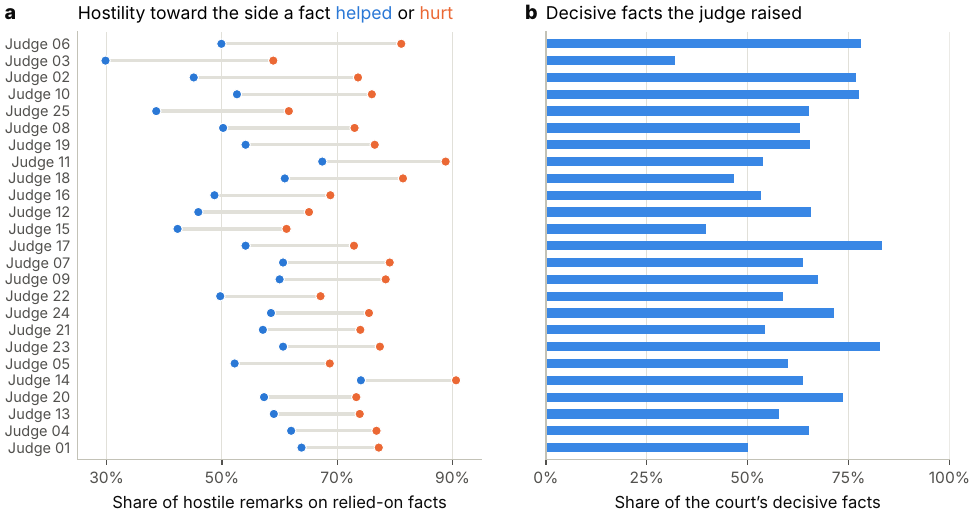}
\caption{\textbf{Judges differ in how clearly they telegraph.} Panel (a) reports the fraction of each focal judge's remarks at argument, restricted to the facts on which the court ultimately relied, that are hostile to the party helped by each fact (blue) or hostile to the party hurt by each fact (orange). Panel (b) reports the fraction of the court's ultimate relied-upon facts that were each focal judge's own argument concerns. In both panels, judges are ordered according to the differences in (a).}
\label{fig:judge_facts}
\end{figure}

\paragraph{On decisive facts, judges slow down} Speech Remarks that mention decisive facts are more measured Mentioning a decisive fact is a sign of deliberateness. Remarks that mention decisive facts are given more slowly (speech rate $-0.24$ SD, 95\% interval $-0.25$ to $-0.24$, within judge) and at a slightly lower pitch ($-0.05$, $-0.07$ to $-0.04$) than remarks not linked to any relied upon fact; loudness is not different ($+0.01$, $-0.01$ to $0.03$; \cref{fig:facts}c). Furthermore, remarks mentioning decisive facts are hostile more often (by 25 pp) and are interruptions 3.6 points more often. The increased pitch in a judge's arguments that we identified as relating to the side which the judge would vote against was thus a relative marker: a marker of difference between sides. Within an argument, it was delivery, rather than raised voices, that marks remarks that address the facts the judges found decisive. Delivery, however, does not always point to remarks that mention decisive facts. Using a remark's stance, pitch, loudness, speech rate and whether it was an interruption, a classifier identifies remarks mentioning decisive facts with an AUC of 0.624 (or 0.650 if also the length of the remark, its position in the argument and in a run of follow up questions is included).

\paragraph{Judges differ in how clearly they telegraph} For every focal judge, there is a stronger tendency to side against the side which is harmed by the facts she relied on compared to the tendency to side against the side which the facts she relied on benefit, as expected, \cref{fig:judge_facts}a. The difference ranges between 13 percentage points (Judge 01) and 31 (Judge 06) with a median of 19. The portion of decisive facts in a decision that a judge raises herself ranges between 32\% (Judge 03) and 83\% (Judge 17) \cref{fig:judge_facts}b. There is no clear relation between these two numbers (Spearman= 0.10): a judge who raises many facts that are decisive for the case is not necessarily one whose hostility is clearly directed at the side that is harmed by the very facts she relies on.

\subsection{Some issues do not weigh more than others}

\begin{figure}[htbp]
\centering
\includegraphics[width=\textwidth]{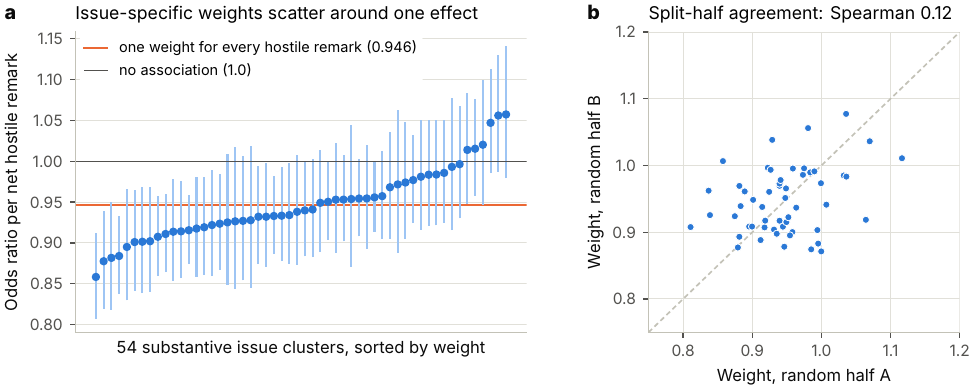}
\caption{\textbf{Issue-specific weights do not replicate.} (a) Odds ratio of an appellant win per each net hostile remark towards the appellant, meaning hostile remarks towards the appellant subtracting those towards the appellee, for each of 54 substantive issue clusters. Shaded areas indicate 95\% confidence intervals from one logistic regression model with fixed effects for court and case area (n=8,581 appeals). Pooled odds ratio per each hostile remark towards any issue shown in orange. (b) Model weights estimated from a random split of the appeals in half. Spearman correlation across repeated random splits averages 0.12.}
\label{fig:issues}
\end{figure}

If the content of a challenge mattered beyond its direction, hostility on some issues would predict outcomes more strongly than hostility on others. We tested this with the issue clusters of \cref{sec:measure}. Pooling all issues, each net hostile remark toward the appellant lowers the odds that the appellant wins by 5.4\% (odds ratio 0.946), with court and case-area fixed effects. Estimated issue by issue, the 54 substantive weights scatter around this common value (\cref{fig:issues}a), and the scatter is mostly noise. The between-issue standard deviation of the log-odds weights is about 0.03, smaller than their average standard error of 0.035, and weights estimated on two random halves of the appeals barely agree (Spearman 0.12, standard deviation 0.10 across random splits; \cref{fig:issues}b). Sixteen issue weights are significantly below 1 after false-discovery-rate control \citep{benjamini1995controlling}, and none is significantly above it.

The results are the same if we group hostility by broad family: hostility to facts and the record predicts affirmance slightly more than hostility to legal doctrine does (odds ratios of 0.936 and 0.954 per net hostile remark, respectively), but the difference is not significant (95\% interval of log-odds difference between categories $-0.039$ to $0.000$); hostility to procedural matters yields an odds ratio of 0.944. At the level of this grouping, whether hostility is to the facts, the record, or the law is not predictive; hostility itself is.

\section{Panels, lawyers, dissents, and timing}
\label{sec:panels}

The argument itself is just one source of information about the appeal. In this section we place signals from the argument alongside three signals that are better documented (about the panel, the lawyers, and the rare dissent) and explore what the argument tells us about the time to decision.

\subsection{Panel composition and the argument carry separate information}

\begin{figure}[htbp]
\centering
\includegraphics[width=\textwidth]{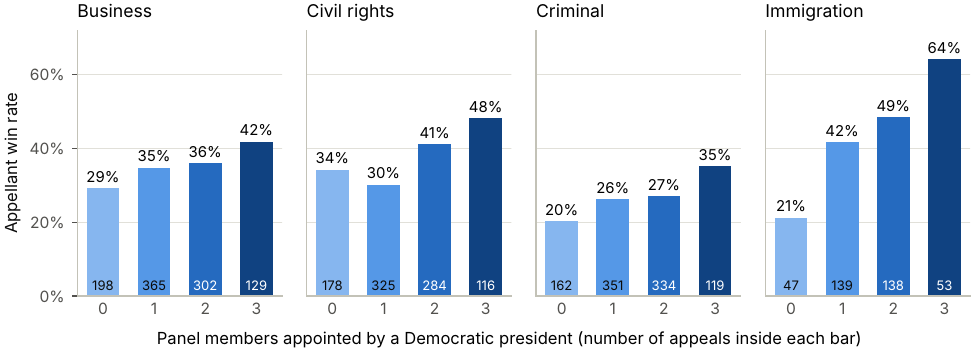}
\caption{\textbf{Panel composition.} These figures are the percentage of cases in which the appellant won, by the number of appeals panel members appointed by Democrats among appeals in which we know all three members' appointing parties for (a) business and commercial appeals, (b) civil rights and employment appeals, © criminal appeals, and (d) immigration appeals. The number inside the bars is the number of appeals in the category.}
\label{fig:panels}
\end{figure}

Panels with more judges appointed by Democratic presidents ruled for the appellant more often across all four areas \cref{fig:panels} (as with results previously observed in circuit courts \citep{sunstein2006political}). Immigration petitions presented the greatest gradient, with the appellant prevailing in 21\% of appeals before a panel with no Democratic appointee and 64\% in those with three. Business and commercial appeals presented the least, 29\% and 42\%, respectively. The trend was consistent with individual votes (M1). In all four areas, Democratic appointees voted for the appellant more often than Republican appointees, by 9.1 points in immigration appeals (52.6\% for the appellant vs. 43.5\%) and by 2.3 to 3.6 points in the other areas.

Again, the panel's partisan make-up has an effect beyond its relevance for the argument we observe. In a model of votes with fixed effects for each judge and each case area, a one-SD more Democratic panel raises the odds of a vote for the appellant by 16\% (odds ratio of 1.159; 17,975 votes with known party). When adding the seven argument measures, this effect barely changes (1.19; 13,327 votes with complete measures), and effects of hostility and pitch are still large in this party-inclusive model (odds ratios 0.600 and 0.869). This suggests that the hostility and argument measures, which target behavior, capture something that simple counts of partisan politics do not. Bench reactions to an argument contain information about panel composition; panel composition contains information about bench reactions that are not accessible from argument counts alone.

\begin{table}[htbp]
\centering
\caption{\textbf{Whom judges challenge when the government defends.} Percentage of rude comments which a judge directs at the attorney for the government and at the attorney for the party contesting the government in appeals decided in which the federal/state/local government is not the appellant but is the appellee. Results by appointing party for each judge (votes in parentheses).}
\label{tab:govt}
\small
\begin{tabular}{@{}lllll@{}}
\toprule
& \multicolumn{2}{c}{Democratic appointees} & \multicolumn{2}{c}{Republican appointees} \\
\cmidrule(lr){2-3}\cmidrule(l){4-5}
Area & To government & To challenger & To government & To challenger \\
\midrule
\rowcolor{rowtint} Immigration & 48.9\% & 36.6\% \; (1,148) & 42.7\% & 61.1\% \; (900) \\
Criminal & 44.3\% & 48.7\% \; (2,334) & 38.7\% & 56.6\% \; (2,250) \\
Civil rights and employment & 46.0\% & 43.4\% \; (875) & 45.5\% & 53.4\% \; (868) \\
Business and commercial & 37.9\% & 50.9\% \; (154) & 43.4\% & 52.4\% \; (169) \\
\bottomrule
\end{tabular}
\end{table}

\paragraph{Party shapes whom judges challenge} Everywhere judges appointed by Republican presidents speak to challengers to the government's position with more hostility than to the government's lawyer \cref{tab:govt}. Democratic appointees do so in criminal and business appeals but not in civil rights and employment appeals (46.0\% versus 43.4\%). In immigration appeals, by contrast, Democratic appointees exhibit the opposite asymmetry: 48.9\% of the remarks directed at the government's lawyer are hostile as compared with only 36.6\% of the remarks directed at the petitioner's lawyer. Note that the asymmetry between Republican and Democratic appointees is greatest in the immigration area, where the voting asymmetry is also greatest. The argument thus reflects the partisanship seen in the vote.

\subsection{Lawyers}

\begin{table}[htbp]
\centering
\caption{\textbf{Lawyers.} Appellant win rate and average proportion of hostile remarks to lawyer as a function of the type of lawyer who argued each side. Types are based on lawyer self-introductions. Types with fewer than 50 appeals on a side and unclassified introductions are not plotted.}
\label{tab:lawyers}
\small
\setlength{\tabcolsep}{5pt}
\begin{tabular}{@{}lrrrrrr@{}}
\toprule
& \multicolumn{3}{c}{Arguing for the appellant} & \multicolumn{3}{c}{Arguing for the appellee} \\
\cmidrule(lr){2-4}\cmidrule(l){5-7}
Lawyer & Appeals & Appellant won & Hostile & Appeals & Appellant won & Hostile \\
\midrule
Federal government & 171 & 60.2\% & 48.6\% & 3,361 & 30.9\% & 45.0\% \\
State or local government & 258 & 48.4\% & 52.1\% & 850 & 33.9\% & 45.3\% \\
Private counsel & 5,383 & 36.0\% & 51.5\% & 3,447 & 36.8\% & 47.9\% \\
Public defender or appointed & 1,970 & 26.3\% & 55.2\% & 168 & 47.6\% & 49.6\% \\
Self-represented & 139 & 18.7\% & 33.6\% & -- & -- & -- \\
\bottomrule
\end{tabular}
\end{table}

Who argues has a lot to do with who wins, but levels of hostility to lawyers do not line up in this way \cref{tab:lawyers}. For example, the federal government wins 60\% of arguments when it is the appellant, but self-represented appellants only win 19\%. Yet self-represented litigants experience the lowest levels of hostility of any type of lawyer (34\%): judges say less hostile things to them, but still rule against them more. Levels of hostility for different types of lawyers thus provide little guidance to outcomes; this is why all measures in this paper compare the two sides in the same argument.

\begin{figure}[htbp]
\centering
\includegraphics[width=\textwidth]{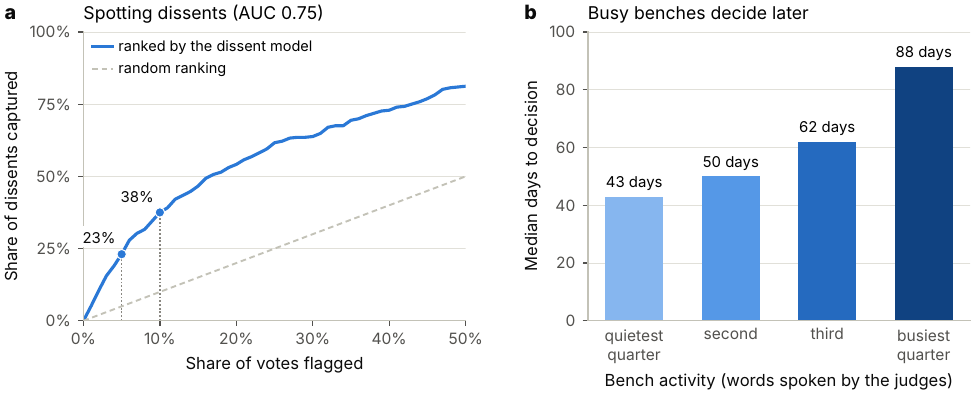}
\caption{\textbf{Dissents and timing.} (a) Fraction of dissents detected by flagging the top fraction of votes according to the ranking from our cross-validated dissent model. The model was trained on 16,068 votes from appeals where two or more judges discussed both issues in an appeal (there were 373 dissents in this set). Dotted lines indicate fraction of detected dissents at the top 5\% and top 10\% of votes. Dashed line corresponds to randomly ranking votes. (b) Median number of days from argument to decision as a function of quartile of judges' total words at argument. 8577 appeals.}
\label{fig:dissent}
\end{figure}

As appellants, public defenders generally have lower success rates than private attorneys do (26\% vs. 36\%). However, this disparity is explained by the different types of cases that public defenders take on. When public and private attorneys take criminal appeals against the federal government, defendants who had a public defender or appointed attorney win 23.4\% of the 1,534 appeals while those with private counsel win 21.0\% of the 391.

\subsection{Dissents}

Although dissents are rare (487 of 23,347 votes, 2.1\%), their incidence correlates with differences between judges in argumentation. On average, the judge who dissents perceives a different gap between positions than the other judges. The weighted sum of the three judges' gaps and the difference between their values has an AUC of 0.746 to rank votes by their likelihood of being dissented (\cref{fig:dissent}a). The first 5\% of votes in this ranking contains 23\% of the dissents, the first 10\%, 38\% of them. A single measure (judges' signed hostility gap and colleagues' average gap, product of their difference and average) is at 0.706. Disagreement in hostility gaps between judges at the level of the appeal (not of the vote) allows prediction of split votes with an AUC of 0.68 (6,432 appeals, 5.8\% split). The model in \cref{sec:hidden} predicted 14 of 31 dissents in the unknown appeals.

\subsection{Timing and publication}

This paper also considers factors predicting the time to decision by the court. The median appeal was decided in 60 days, from argument: 26 days for unpublished decisions, 115 days for published decisions and 127 days for decisions that had a dissenting opinion. Busier benches took longer to decide appeals, 43 days if the judges wrote the fewest words per quartile to 88 days if the judges wrote the most words \cref{fig:dissent}b . Busier courts were also more likely to publish their decisions (55\% of appeals compared to 42\%), and were more likely to rule in favour of the appellant (44\% compared to 23\%). Length of argument, words written by judges and questions posed by judges are all weakly correlated with time to decision (Spearman correlations of 0.31, 0.19 and 0.17), and these features can explain 19\% of the variance of the logarithm of days to decision with cross-validated models. The features from the arguments also increase the area under the curve for predicting publication from 0.762 (using court and area of the case) to 0.802.

\section{Robustness}
\label{sec:robust}

Variations in sample definition, measures and specification do not change our two primary results (\cref{tab:robust}). For hostility, the odds ratio is between 0.566 and 0.633 for every standard deviation across all variants. For pitch, it is between 0.852 and 0.874.

\begin{table}[htbp]
\centering
\caption{\textbf{Robustness of the two central associations.} Odds ratios from re-estimation on sub-samples, or adding additional controls, for models of hostility and pitch differences reported in \cref{tab:assoc} (based on a joint model for the seven gaps, court and case-area fixed effects and standard errors clustered by case). All estimates have $p<0.001$ Odds ratios. reported per standard deviation of the hostility and pitch gaps.}
\label{tab:robust}
\small
\begin{tabular}{@{}llrcc@{}}
\toprule
& Variant & Votes & Hostility & Pitch \\
\midrule
\rowcolor{rowtint} & Main estimate & 16,927 & 0.611 & 0.870 \\
\addlinespace
\multirow{3}{*}{Measurement} & Speakers named by the transcription service only & 16,505 & 0.611 & 0.859 \\
& Stance from LLM-A, votes labeled by both models & 5,054 & 0.627 & 0.856 \\
& Stance from LLM-B, same votes & 5,054 & 0.633 & 0.856 \\
\addlinespace
\multirow{7}{*}{Sample} & Focal judges only & 7,627 & 0.619 & 0.866 \\
& Other judges only & 9,300 & 0.607 & 0.868 \\
& Published decisions only & 7,774 & 0.611 & 0.874 \\
& Unpublished decisions only & 9,153 & 0.624 & 0.872 \\
& Excluding partial reversals & 14,790 & 0.566 & 0.852 \\
& Excluding dissenting votes & 16,544 & 0.599 & 0.871 \\
& Excluding arguments in 2020--2021 & 13,484 & 0.623 & 0.868 \\
\addlinespace
Specification & Judge and year fixed effects added & 16,927 & 0.601 & 0.868 \\
\bottomrule
\end{tabular}
\end{table}

\paragraph{Measurement} After removing 4.7\% of our recordings where LLM-A assigned speaker names rather than the speech transcription service we did, both estimates remain the same. In the 5054 votes where remarks were labeled by both LLM-A and LLM-B the estimates for hostility are 0.627 and 0.633 using the labels from these two stances respectively. Note that the estimate for the pitch does not rely on any language model.

\paragraph{Sample} Association the same for 25 focal judges and 467 judges who sat on panels with the focal judges, showing that focal-judge design is not driving associations. Association the same for published and unpublished opinions. If we exclude partial reversals which we code as appellant wins but which are less certain, association with hostility increases (0.566). If we exclude dissenting votes (the only type of vote which is different from the outcome of the panel) association hardly changes. Finally if we exclude 2020 and 2021 where many arguments were held remotely and recording conditions were different, association hardly changes.

\paragraph{Specification} For additional robustness we include fixed effects for each judge and year. This specifies that these associations can only be identified from each judge's own variation over time. There, we find associations identical to the pooled association (0.601 and 0.868). A hierarchical model like that of \cref{sec:reactions} yields the same pooled associations (0.556 and 0.859 in terms of odds ratios), and each area estimate is positive and points in the same direction (hostility: 0.536 -- 0.769; pitch: 0.845 -- 0.887).

\paragraph{Placebos} If the outcomes of different appeals are shuffled but panel votes are kept intact, the signal disappears: the cross-validated AUC of the model predicting votes from arguments only drops to 0.48 from 0.682, and that of the model predicting cases from arguments only drops to 0.486 from 0.770.

\paragraph{Stability over time and label contamination} The gap in the signal from these stance variables is robust and quite large (AUC of hostility gap between 0.636 and 0.719 across 2017--2026, AUC of pitch gap between 0.559 and 0.618) \cref{tab:years}. This stability is noteworthy because stance labels generated with a language model could introduce a bias that inflates signal in earlier decisions, where cases are more likely to be within any model's training data and labels could be contaminated by known outcomes, but signal is strongest in the most recent arguments (AUC 0.719) in 2026.

\section{Discussion}
\label{sec:discussion}

\subsection{What the bench reveals}

Appellate judges reveal their leanings at argument, and they reveal them mainly through whom they challenge. Across 23,347 votes in seven circuits, the asymmetry of a judge's hostility between the two sides is the dominant signal, it points the same way for every focal judge and at the Supreme Court, and it is strong enough that a model reading the transcript of an appeal decided after its training data calls four outcomes in five. Pitch adds a second, weaker signal that reproduces the Supreme Court finding in a new setting. Counts of questions and words, the measures on which most earlier work relied, carry little information once stance is known.

The fact-level link suggests what the hostility is about. Judges raise most of the facts that the court later calls decisive, they challenge the side those facts hurt far more than the side they help, and they slow down when discussing them. In this sense the bench debates the reasons of the eventual opinion with the lawyers before the opinion is written. Whether those reasons were settled before argument or formed during it, our data cannot say. The associations are equally consistent with judges who arrive with a view and test it, and with judges whose view forms as the argument goes. The early-prediction results, in which much of the signal appears in the first minutes, are more naturally read under the first account, but they do not exclude the second.

\subsection{Implications}

\paragraph{For research on courts} Transcript-based stance measures capture most of what argument reveals and are cheap to produce at scale with a language model audited by a second one. Audio is worth measuring as an independent check that does not depend on any model's reading, but an analysis without it loses little. Measures should compare the two sides within an argument: levels of hostility differ across lawyer types and areas for reasons unrelated to the outcome (\cref{tab:lawyers}).

\paragraph{For evaluating language models} Accuracy on decided cases is not a good indicator of predictive ability. For instance, for decided appeals from before the model's training data cutoff date, our model recognizes 11\% of the captions and can achieve 0.62 AUC from the caption alone; on post-cutoff decisions, its performance was 0.52. We recommend benchmarkers to base their predictions benchmark on cases that were decided after the date on which data used to train the evaluated models was generated and to report memorization probes.

\paragraph{For practice} There is a probabilistic nature to our signal. The best predictive model that we created classified one in five appeals incorrectly. The signal in the data is also uneven. The ``hostility gap'' predicts individual votes with an AUC of 0.73 for the third of votes where the gap is largest (in absolute value), and 0.56 for the third where the gap is smallest. Our signal models do particularly poorly on immigration appeals. Thus, reading hostility from the bench tells you something but it is not certain and not uniform. For example, even within the tenth of votes with the most hostility towards the appellant, 18\% were won by the appellant.

\subsection{Ethics and law}
\label{sec:ethics}

Analyses of individual judges raises questions that anonymity in an aggregate study does not. For instance, knowing which judge's rulings tend to be easier or harder to read could be used to select forums, to adapt one's arguments to that particular judge, or to hold judges to account publicly. In France, reuse of judges' identity information for ``the purpose or effect of evaluating, analyzing, comparing or predicting their professional practices'' is criminal \citep[art.~33]{france2019justice}. In the European Union, systems intended to assist ``judicial authorities in researching and interpreting facts and laws'' are considered ``high risk'', as are other emotion recognition systems (although systems designed to ``infer the emotions of people in their working environment'' are outright prohibited), but where systems are ``developed and put into use solely for the purpose of scientific research'' they are excluded from regulation \citep{euaiact2024}. Some jurisdictions in the United States regulate voiceprints as ``biometric identifiers'' \citep{bipa2008}.

We took these concerns into account when designing the study. All judges, justices and circuits are referenced with randomized names, and the mapping between labels and judge names is not released or included with the data used in the analysis. The paper also excludes any case name, party name, lawyer name, docket number, verbatim quotations, or results by circuit, with per-judge results only in masked form (\cref{app:judges}). The acoustic features we use are summary statistics of pitch, loudness and speech rate for each individual remark. We neither built nor retained voiceprints of any kind. Instead, individual speakers are identified within each recording using the roster of judges on the panel and linguistic clues in the conversation itself. Recordings of oral arguments and opinions are public records of public proceedings.

Two uses of this work would concern us. Outcome predictions should not be used to make decisions about litigants, such as whether to fund or settle an appeal, without human review, because the errors fall on people with no say in the model. And per-judge readability scores, even masked, should not be re-identified and published, for the reasons that motivated the French prohibition.

\subsection{Limitations}

\paragraph{Sample} We studied the seven federal courts of appeals that produce recordings for this archive; other courts and circuits not sampled here may behave differently. We concentrated on 25 judges and appeals in four case areas, so the data is not a random sample of appealed cases and pooled statistics about it (e.g. the win rate of appellants) describe this sample only. Most of these cases were argued after 2016.

\paragraph{Measurement} Automatic speech recognition, speaker attribution, stance label generation, disposition labels, case area, and type of lawyer are from the Supreme Court Database . All except speaker attribution have been validated \cref{tab:validation} . Only speaker attribution has been validated against human labels, but only for SCOTUS. Each has some error. Approximately 5\% of all remarks have a pitch associated with the other sex, a reasonable approximation of speaker attribution error. The two stance labels agree on 89\% of all remarks. The fact links are based on a model trained on both the opinion and remarks read simultaneously. Because attribution and stance label error bias the results towards zero, we are unlikely to have identified effects that do not exist, although errors in fact links could overstate the degree to which the argument is tied to the opinion. Our acoustic features are rather coarse and the political party of the appointing president is unknown for 23\% of votes.

\paragraph{Outcomes} We regard all partial reversals as victories for the appellant. We infer the votes cast from the outcome and (for dissents only) from the authorship line. Because concurrences often suggest disagreement with the Court's reasoning but not its result, we do not disaggregate their content.

\paragraph{The hidden-outcome test} These experiments focused on one particular language model, 279 appeals, and three months of decision memos. The findings are specific to that period and that model, and models evolve. Memorization of outcomes can be ruled out from this test but familiarity with the arguments themselves cannot -- particularly since 80\% of appeals were argued prior to our model's data cutoff date, and that body of arguments is publicly available.

\paragraph{Causality} All results are associations. Judges' reactions probably indicate their views on issues that may also be involved in their decisions, but nothing in this paper demonstrates that cases argued with less overt attorney hostility would have been won.

\subsection{Conclusion}

This paper set out to measure what appellate judges reveal at oral argument, through which channels, and whether it is enough to call outcomes that have not been published. We built a validated pipeline that turns recordings and opinions into judge-by-case-by-side measures of content, delivery, and stance, and linked the opinions' reasons back to the argument. The bench's asymmetric hostility is the main signal; pitch adds a weaker one; and a language model reading the transcript of appeals decided after its training data calls 80\% of outcomes correctly, without help from audio or the judges' past cases. Judges raise and press the facts that will decide the case. The next steps are to test whether these signals hold in courts that do not publish recordings, through transcripts alone, and to study the cases in which the bench's reactions and the outcome disagree, which are the cases in which argument may have changed a mind.

\bibliographystyle{plainnat}
\bibliography{refs}

\clearpage
\appendix
\section{Variable definitions}
\label{app:vars}

\begin{table}[H]
\centering
\caption{\textbf{Measures.} We aggregate our remark-level measures of $\times$ appeal to characterize the two sides of a dispute ($\times$ appellant and appellee), and, unless otherwise stated, all analyses employ the difference (appellant minus appellee) between them.}
\label{tab:vars}
\small
\begin{tabular}{@{}L{3.7cm}L{11.3cm}@{}}
\toprule
Measure & Definition \\
\midrule
Side at the lectern & Side of the most recent lawyer turn of at least 25 words; each judge remark is assigned to it \\
Hostility, support & Share of a judge's remarks of at least three words to a side labeled hostile or supportive (\cref{tab:codebook}) \\
Pitch & Median fundamental frequency of a remark (autocorrelation method, 60--500 Hz, at least 30 voiced frames), standardized within judge; mean over remarks to a side \\
Loudness & Mean intensity of a remark, standardized within judge \\
Speech rate & Words per second for remarks of at least five words and 0.8 seconds, standardized within judge \\
Words, questions, turns & Words spoken, question marks in the transcript, and speaking turns by the judge while a side is at the lectern \\
Interruption & Judge turn beginning less than 0.35 seconds after a lawyer's turn ends, when the lawyer's last sentence is unfinished \\
Response latency & Median gap between the end of a lawyer's turn and the start of the judge's next turn \\
Bench share & Fraction of all words spoken while a side is at the lectern that come from the judges \\
Lawyer reaction & A lawyer's pitch or speech rate after hostile judge remarks minus after neutral ones, standardized within appeal and side \\
Vote & 1 if the judge's vote favored the appellant: the panel outcome, reversed for a dissenting judge \\
Appellant win & Reversal or vacatur, in whole or in part \\
Net hostile remarks & Hostile remarks to the appellant minus hostile remarks to the appellee, within an issue cluster \\
\bottomrule
\end{tabular}
\end{table}

\section{Codebooks}
\label{app:codebook}

\begin{table}[H]
\centering
\caption{\textbf{Stance codebook.} To these transcriptions, we applied the following scheme to code judges' remarks to the positions of the lawyer speaking: Each judge remark with three or more words was labeled as positive, negative, or uncommitted with respect to the lawyer's position. Labeling was by a model which was shown only the first 80 words of the judge remark and the first 30 words of the prior speaker's utterance, in batches of 50 remarks within the same argument. The labeling model was not told what position the lawyer was arguing or the direction of the appeal decision.}
\label{tab:codebook}
\small
\begin{tabular}{@{}L{2.6cm}L{9.2cm}r@{}}
\toprule
Label & Definition & Share of circuit remarks \\
\midrule
Hostile or skeptical & Challenges, attacks, or presses a weakness; sarcastic or incredulous remarks & 53.0\% \\
Neutral & Clarifying, factual, or procedural remarks, simple follow-ups, thanks, and time management & 41.8\% \\
Supportive & Helps the lawyer, suggests a favorable framing, agrees, or is sympathetic & 5.2\% \\
\bottomrule
\end{tabular}
\end{table}

\paragraph{Instruction common to all labels} Each utterance could only be labeled with one sentiment label and sentiment should be attributed to the lawyer that is arguing, not to the mood of the judge.

\paragraph{Facts relied on} For each decision, the coder enumerated up to five facts or legal issues upon which the court relied in deciding the case, listed in order of greatest importance to the decision. For each fact, the coder noted: a short description of the fact; whether the fact favored the appellant's or the appellee's side of the case; the importance of the fact to the decision with one of the following values: 1 if minor, 2 if important, or 3 if decisive; and the numbers of those judge remarks -- up to 120 remarks, each at least six words long, annotated by the coder as being directed to the appellant's or the appellee's side of the case -- in which a judge discussed this fact. The coder also provided a one-sentence statement of the reason for the decision, which we did not analyze.

\paragraph{Dispositions} Affirmed / reversed or vacated / reversed or vacated in part / dismissed. We identified decision outcomes from beginning and end text of decisions (validated with a rule-based parsing algorithm for decretal language \cref{tab:validation}).

\paragraph{Case areas} Commercial: cases involving business contracts, commercial disputes, intellectual property, securities, antitrust, insurance, bankruptcy, corporate, banking, and consumer cases. Civil Rights: civil rights cases including constitutional claims against officials, prisoners' claims regarding conditions of confinement, employment discrimination, labor and employee benefit disputes, and employment discrimination due to disability. Criminal: direct appeals of criminal prosecutions including sentencing and supervised release. Immigration: petitions for review of removal and asylum and other immigration decisions. Post-conviction/Habeas: appeals arising from post-conviction and habeas cases. Review of Other Agencies: cases arising from administrative proceedings. Other Civil Appeals: All other appeals classified as ``civil'' in the Judicial Caseload Reports were not sampled in this project.

\paragraph{Lawyer types} Classified from the first sentences of each side's argument: federal government (any federal office or agency); state or local government (including prosecutors and state officials); public defender or court-appointed counsel; private counsel (law firms, in-house counsel, nonprofit and advocacy organizations, and clinics not appointed by the court); self-represented litigant; unclear.

\section{Stability over time}
\label{app:years}

\begin{table}[H]
\centering
\caption{\textbf{Single-signal AUC by year of argument}gap on constituency mean candidate \(vote\) scores for years with at least 300 complete votes. For the raw gap measure no model is fitted; each gap score is used directly.}
\label{tab:years}
\small
\begin{tabular}{@{}lrlll@{}}
\toprule
Year & Votes & Hostility & Pitch & Turns \\
\midrule
2017 & 724 & 0.636 & 0.579 & 0.643 \\
2018 & 1,373 & 0.672 & 0.618 & 0.626 \\
2019 & 1,730 & 0.679 & 0.577 & 0.596 \\
2020 & 1,654 & 0.677 & 0.559 & 0.605 \\
2021 & 1,789 & 0.666 & 0.570 & 0.585 \\
2022 & 1,778 & 0.659 & 0.576 & 0.609 \\
2023 & 1,795 & 0.647 & 0.595 & 0.619 \\
2024 & 1,990 & 0.674 & 0.597 & 0.605 \\
2025 & 1,897 & 0.693 & 0.602 & 0.608 \\
2026 & 890 & 0.719 & 0.585 & 0.629 \\
\bottomrule
\end{tabular}
\end{table}

\section{Issue clusters}
\label{app:issues}

\begin{table}[H]
\centering
\caption{\textbf{Issue families.} 70 clusters contained in each family, remarks by judges which are eight words and longer, and the odds ratio that the appellant wins for each net number of hostile remarks made against the appellant on issues related to the family. Logistic regression at the case level, with fixed effects for courts and case areas. 95\% confidence intervals are shown in square brackets.}
\label{tab:families}
\small
\begin{tabular}{@{}lrrl@{}}
\toprule
Family & Clusters & Remarks & Odds ratio [95\% CI] \\
\midrule
Facts and the record & 23 & 121,751 & 0.936 [0.926, 0.945] \\
Legal doctrine & 33 & 145,015 & 0.954 [0.946, 0.962] \\
Procedure and time & 11 & 38,366 & 0.944 [0.900, 0.989] \\
Other & 3 & 12,252 & 0.950 [0.914, 0.988] \\
\bottomrule
\end{tabular}
\end{table}

\begin{table}[H]
\centering
\caption{\textbf{The 16 issue clusters whose weight differs from 1 after false-discovery-rate control.} Names are the names that LLM-A ascribed to the most central quotes in each cluster. For each net hostile quote toward the appellant, we calculated the odds ratio and 95\% CI. $q$ is the adjusted $p$ value (false discovery rate). All are < 1.}
\label{tab:issues_sig}
\small
\setlength{\tabcolsep}{4pt}
\begin{tabular}{@{}L{7.3cm}lrll@{}}
\toprule
Issue cluster & Family & Remarks & Odds ratio [95\% CI] & $q$ \\
\midrule
Checking for colleagues' final questions & Procedure & 3,638 & 0.743 [0.601, 0.918] & 0.035 \\
Plea Agreements and Sentencing Considerations & Legal & 5,619 & 0.858 [0.807, 0.912] & 0.000 \\
Appellate Jurisdiction and Appealability & Legal & 4,347 & 0.880 [0.822, 0.942] & 0.004 \\
Insurance Policy Coverage and Interpretation & Legal & 2,570 & 0.882 [0.818, 0.950] & 0.009 \\
Sales, Pricing, and Market Evidence & Facts, record & 5,691 & 0.885 [0.838, 0.934] & 0.000 \\
Evidentiary Support for Factual Findings & Legal & 4,561 & 0.895 [0.830, 0.966] & 0.034 \\
Existence and Strength of Record Evidence & Facts, record & 5,267 & 0.900 [0.840, 0.964] & 0.022 \\
Statutory Language and Ambiguity & Legal & 3,904 & 0.901 [0.838, 0.969] & 0.035 \\
Arguments and Evidence in the Record & Facts, record & 6,066 & 0.905 [0.843, 0.971] & 0.035 \\
District Court's Consideration and Rulings & Facts, record & 8,298 & 0.909 [0.861, 0.960] & 0.007 \\
Evidence Supporting Her Testimony and Conduct & Facts, record & 5,832 & 0.911 [0.865, 0.961] & 0.007 \\
District Court Findings and Disputed Evidence & Facts, record & 5,405 & 0.913 [0.853, 0.977] & 0.041 \\
Jury Instructions and Trial Record & Facts, record & 7,859 & 0.915 [0.874, 0.958] & 0.003 \\
Client Knowledge, Conduct, and Responsibility & Facts, record & 4,419 & 0.916 [0.858, 0.977] & 0.039 \\
Waiver of Objections and Relief Eligibility & Legal & 4,854 & 0.918 [0.859, 0.980] & 0.048 \\
Record Support for Testimony and Inferences & Facts, record & 7,657 & 0.932 [0.886, 0.981] & 0.038 \\
\bottomrule
\end{tabular}
\end{table}

\section{Data, code, and reproducibility}
\label{app:data}

\paragraph{Sources} Oral-argument recordings of the federal courts of appeals and written opinions were obtained from a non-profit legal-data archive that redistributes court records. Biographical data on federal judges, including the appointing president, are public. Supreme Court recordings with speaker-timed transcripts and justices' votes come from public research databases.

\paragraph{Models} LLM-A, LLM-B, and LLM-C refer to large language models from different providers which were accessed through their APIs in October 2026 . Speech recognition and speaker separation are performed by a commercial speech recognition service. The embedding models used to compute issue clusters and to perform retrieval are commercial and open text-embedding models. We are intentionally not naming these services here because our results are not intended to evaluate or to endorse any of these services. The measurement checks in \cref{sec:validation} are what make it possible to use these services.

\paragraph{Availability} The recordings and opinions described here are publicly available. Derived data at the level of masked judges and code used in the analysis are available upon request to the corresponding author under a data use agreement that forbids researchers from re-identifying judges. The key that associates masked judge labels with judge names is not distributed.
\section{Per-judge and per-justice results}
\label{app:judges}

Results per judge are reported under random labels. To avoid re-identification, we do not report the number of votes cast by each judge (all between 286 and 513), their vote shares, their court, or the areas of the cases in which they sat.

\begin{table}[H]
\centering
\caption{\textbf{Focal judges: discrimination and judge-specific slopes.} Top: area under the ROC curve for individual gaps for the individual judge's votes (with 95\% bootstrap CIs); ``model'' refers to area under the ROC curve of our cross-validated gradient boosted model for votes, again for the individual judge's votes. Bottom: posterior means (SDs) of judge specific coefficients for gaps from our hierarchical model, in units of log odds per SD.}
\label{tab:judges}
\footnotesize
\begin{tabular}{@{}lllllll@{}}
\toprule
& \multicolumn{4}{c}{AUC $\uparrow$} & \multicolumn{2}{c}{Hierarchical slope} \\
\cmidrule(lr){2-5}\cmidrule(l){6-7}
Judge & Hostility & Pitch & Questions & Model & Hostility & Pitch \\
\midrule
Judge 01 & 0.63 [0.54, 0.72] & 0.56 [0.46, 0.65] & 0.61 & 0.60 & $-0.44$ (0.14) & $-0.12$ (0.09) \\
Judge 02 & 0.60 [0.55, 0.65] & 0.59 [0.53, 0.64] & 0.52 & 0.64 & $-0.43$ (0.12) & $-0.19$ (0.08) \\
Judge 03 & 0.65 [0.60, 0.71] & 0.57 [0.51, 0.64] & 0.55 & 0.68 & $-0.61$ (0.14) & $-0.13$ (0.07) \\
Judge 04 & 0.64 [0.57, 0.70] & 0.60 [0.54, 0.68] & 0.61 & 0.68 & $-0.56$ (0.14) & $-0.23$ (0.08) \\
Judge 05 & 0.60 [0.52, 0.68] & 0.51 [0.42, 0.58] & 0.53 & 0.61 & $-0.48$ (0.15) & $-0.10$ (0.08) \\
Judge 06 & 0.77 [0.71, 0.83] & 0.72 [0.65, 0.79] & 0.68 & 0.74 & $-0.59$ (0.12) & $-0.11$ (0.08) \\
Judge 07 & 0.72 [0.64, 0.79] & 0.64 [0.55, 0.71] & 0.65 & 0.68 & $-0.72$ (0.14) & $-0.21$ (0.08) \\
Judge 08 & 0.63 [0.55, 0.70] & 0.60 [0.53, 0.68] & 0.61 & 0.65 & $-0.35$ (0.12) & $-0.19$ (0.08) \\
Judge 09 & 0.67 [0.60, 0.73] & 0.57 [0.51, 0.64] & 0.60 & 0.69 & $-0.53$ (0.11) & $-0.18$ (0.08) \\
Judge 10 & 0.72 [0.67, 0.77] & 0.62 [0.56, 0.68] & 0.54 & 0.69 & $-0.72$ (0.12) & $-0.17$ (0.09) \\
Judge 11 & 0.80 [0.73, 0.85] & 0.51 [0.44, 0.57] & 0.64 & 0.78 & $-0.93$ (0.14) & $-0.15$ (0.09) \\
Judge 12 & 0.71 [0.64, 0.79] & 0.61 [0.54, 0.68] & 0.55 & 0.71 & $-0.80$ (0.16) & $-0.15$ (0.08) \\
Judge 13 & 0.61 [0.55, 0.67] & 0.52 [0.46, 0.58] & 0.54 & 0.66 & $-0.43$ (0.11) & $-0.11$ (0.08) \\
Judge 14 & 0.72 [0.66, 0.77] & 0.60 [0.53, 0.67] & 0.67 & 0.69 & $-0.65$ (0.13) & $-0.18$ (0.09) \\
Judge 15 & 0.65 [0.56, 0.73] & 0.49 [0.42, 0.56] & 0.55 & 0.67 & $-0.60$ (0.15) & $-0.07$ (0.08) \\
Judge 16 & 0.69 [0.62, 0.76] & 0.61 [0.53, 0.68] & 0.53 & 0.65 & $-0.69$ (0.14) & $-0.25$ (0.08) \\
Judge 17 & 0.73 [0.67, 0.78] & 0.63 [0.56, 0.70] & 0.52 & 0.70 & $-0.92$ (0.15) & $-0.17$ (0.09) \\
Judge 18 & 0.57 [0.51, 0.63] & 0.52 [0.45, 0.58] & 0.55 & 0.61 & $-0.25$ (0.11) & $-0.09$ (0.08) \\
Judge 19 & 0.67 [0.60, 0.74] & 0.58 [0.51, 0.65] & 0.57 & 0.67 & $-0.54$ (0.12) & $-0.13$ (0.09) \\
Judge 20 & 0.62 [0.55, 0.69] & 0.58 [0.52, 0.64] & 0.55 & 0.62 & $-0.36$ (0.12) & $-0.12$ (0.09) \\
Judge 21 & 0.57 [0.50, 0.63] & 0.54 [0.47, 0.60] & 0.57 & 0.63 & $-0.20$ (0.11) & $-0.14$ (0.08) \\
Judge 22 & 0.62 [0.57, 0.68] & 0.56 [0.51, 0.62] & 0.51 & 0.66 & $-0.41$ (0.09) & $-0.20$ (0.08) \\
Judge 23 & 0.66 [0.61, 0.70] & 0.64 [0.58, 0.68] & 0.57 & 0.69 & $-0.46$ (0.10) & $-0.19$ (0.08) \\
Judge 24 & 0.80 [0.73, 0.85] & 0.57 [0.49, 0.65] & 0.68 & 0.80 & $-0.80$ (0.13) & $-0.14$ (0.08) \\
Judge 25 & 0.69 [0.65, 0.74] & 0.63 [0.58, 0.68] & 0.59 & 0.69 & $-0.61$ (0.10) & $-0.18$ (0.08) \\
\bottomrule
\end{tabular}
\end{table}

\begin{table}[H]
\centering
\caption{\textbf{Focal judges: facts and hidden outcomes.} The friendly-to-hostile ratio of the judge's remarks on facts that were relied on towards the side that fact helped/hurt and the percentage point difference. The fraction of the court's decisive facts mentioned by a judge. Judge's speech speed and pitch on remarks linked to decisive facts versus all other remarks (standard deviations within the judge). The fraction of cases correctly decided by LLM-B and by always guessing affirmance (in appeals with at least four cases with hidden outcomes per judge).}
\label{tab:judges_facts}
\footnotesize
\begin{tabular}{@{}lllllllll@{}}
\toprule
& \multicolumn{3}{c}{Hostile share on relied-on facts} & & \multicolumn{2}{c}{Decisive vs.\ unlinked} & \multicolumn{2}{c}{Hidden outcomes} \\
\cmidrule(lr){2-4}\cmidrule(lr){6-7}\cmidrule(l){8-9}
Judge & Hurt side & Helped side & Gap & Raised & Rate & Pitch & LLM-B & Affirm \\
\midrule
Judge 01 & 77.2\% & 63.8\% & 13.4 & 50\% & $-0.28$ & $-0.06$ & 25\% & 50\% \\
Judge 02 & 73.6\% & 45.1\% & 28.6 & 77\% & $-0.26$ & $0.01$ & 50\% & 50\% \\
Judge 03 & 58.9\% & 29.8\% & 29.1 & 32\% & $-0.14$ & $0.09$ & 83\% & 67\% \\
Judge 04 & 76.8\% & 62.0\% & 14.8 & 65\% & $-0.11$ & $-0.18$ & 80\% & 80\% \\
Judge 05 & 68.7\% & 52.2\% & 16.5 & 60\% & $-0.19$ & $-0.28$ & 92\% & 77\% \\
Judge 06 & 81.1\% & 49.9\% & 31.2 & 78\% & $-0.21$ & $0.01$ & 83\% & 42\% \\
Judge 07 & 79.1\% & 60.6\% & 18.5 & 64\% & $-0.28$ & $-0.13$ & 69\% & 62\% \\
Judge 08 & 73.0\% & 50.2\% & 22.7 & 63\% & $-0.38$ & $-0.05$ & 50\% & 50\% \\
Judge 09 & 78.4\% & 60.0\% & 18.4 & 67\% & $-0.28$ & $-0.04$ & -- & -- \\
Judge 10 & 76.0\% & 52.6\% & 23.4 & 78\% & $-0.23$ & $-0.06$ & -- & -- \\
Judge 11 & 88.8\% & 67.4\% & 21.4 & 54\% & $-0.20$ & $-0.15$ & 90\% & 86\% \\
Judge 12 & 65.1\% & 45.9\% & 19.2 & 66\% & $-0.26$ & $0.08$ & 61\% & 61\% \\
Judge 13 & 73.9\% & 59.0\% & 14.9 & 58\% & $-0.39$ & $-0.16$ & 83\% & 61\% \\
Judge 14 & 90.6\% & 74.1\% & 16.5 & 64\% & $-0.20$ & $0.04$ & 71\% & 86\% \\
Judge 15 & 61.2\% & 42.3\% & 18.8 & 40\% & $-0.20$ & $0.06$ & 95\% & 65\% \\
Judge 16 & 68.8\% & 48.7\% & 20.1 & 53\% & $-0.01$ & $-0.13$ & 83\% & 75\% \\
Judge 17 & 72.9\% & 54.1\% & 18.8 & 83\% & $-0.28$ & $-0.09$ & 100\% & 100\% \\
Judge 18 & 81.4\% & 60.9\% & 20.6 & 47\% & $-0.34$ & $0.03$ & 77\% & 62\% \\
Judge 19 & 76.5\% & 54.1\% & 22.3 & 65\% & $-0.16$ & $0.03$ & 92\% & 77\% \\
Judge 20 & 73.3\% & 57.3\% & 16.0 & 74\% & $-0.29$ & $-0.10$ & 83\% & 58\% \\
Judge 21 & 74.0\% & 57.1\% & 17.0 & 54\% & $-0.31$ & $-0.01$ & 57\% & 71\% \\
Judge 22 & 67.1\% & 49.7\% & 17.3 & 59\% & $-0.14$ & $-0.08$ & 67\% & 33\% \\
Judge 23 & 77.4\% & 60.6\% & 16.7 & 83\% & $-0.17$ & $0.01$ & 67\% & 42\% \\
Judge 24 & 75.5\% & 58.5\% & 17.0 & 71\% & $-0.28$ & $-0.06$ & 86\% & 79\% \\
Judge 25 & 61.6\% & 38.6\% & 23.0 & 65\% & $-0.20$ & $-0.05$ & 71\% & 41\% \\
\bottomrule
\end{tabular}
\end{table}

\begin{table}[H]
\centering
\caption{\textbf{Focal justices.} The AUC of the votes of the justice in the Supreme Court comparison sample for the cross validated model using all signals from argument, voting record, and ideological closeness to the petitioner and for each gap (with 95\% confidence intervals computed by bootstrap).}
\label{tab:justices}
\small
\begin{tabular}{@{}lllll@{}}
\toprule
Justice & Model & Hostility & Pitch & Questions \\
\midrule
Justice A & 0.77 & 0.71 [0.61, 0.80] & 0.62 [0.53, 0.71] & 0.72 \\
Justice B & 0.63 & 0.62 [0.54, 0.69] & 0.47 [0.40, 0.54] & 0.58 \\
Justice C & 0.77 & 0.71 [0.59, 0.82] & 0.57 [0.43, 0.71] & 0.73 \\
Justice D & 0.79 & 0.77 [0.70, 0.83] & 0.55 [0.47, 0.63] & 0.63 \\
Justice E & 0.80 & 0.76 [0.69, 0.83] & 0.63 [0.54, 0.72] & 0.63 \\
\bottomrule
\end{tabular}
\end{table}

\end{document}